\documentclass{article}
\usepackage[utf8]{inputenc}
\usepackage{microtype}
\usepackage{graphicx}
\usepackage{booktabs,array,longtable}
\usepackage{hyperref}
\usepackage[preprint]{icml2027}
\usepackage{amsmath,amssymb,mathtools,amsthm}
\definecolor{needcolor}{rgb}{0.72,0.10,0.10}
\theoremstyle{definition}
\newtheorem{definition}{Definition}
\newtheorem{property}{Property}
\providecommand{\tightlist}{\setlength{\itemsep}{0pt}\setlength{\parskip}{0pt}}
\icmltitlerunning{Do Dead Units Stay Dead? A Unit-Level Study of Loss of Plasticity in Deep Continual Learning}
\begin{document}
\twocolumn[
  \icmltitle{Do Dead Units Stay Dead?\\ A Unit-Level Study of Loss of Plasticity in Deep Continual Learning}
  \begin{icmlauthorlist}
    \icmlauthor{Yating Fang}{wiu}
    \icmlauthor{Hao Wang}{uiuc}
    \icmlauthor{Ahmed Aziz Ezzat}{rutgers}
  \end{icmlauthorlist}
  \icmlaffiliation{wiu}{Western Illinois University}
  \icmlaffiliation{uiuc}{University of Illinois Urbana-Champaign}
  \icmlaffiliation{rutgers}{Rutgers University}
  \icmlcorrespondingauthor{Yating Fang}{y-fang2@wiu.edu}
  \icmlkeywords{loss of plasticity, continual learning, dead units}
  \vskip 0.3in
]
\printAffiliationsAndNotice{}
\begin{abstract}
Networks trained on a long sequence of tasks lose plasticity, the ability to learn new ones. A common hypothesis, behind remedies that reset units, is that units die and stay dead. We test it on continual ImageNet, the benchmark of Dohare et al.~(2024), by following every unit of the last hidden layer through every task. Surprisingly, we find that under the benchmark's own optimizer, stochastic gradient descent (SGD) with momentum, units that go silent do not stay silent: after 98\% of switch-offs, the unit is active again within ten tasks. Past the end of Dohare et al.'s published curve, the network nevertheless collapses, its accuracy suddenly falling to chance level with that layer emptied. However, for most of the run, the network loses plasticity gradually even though its units keep coming back, and the switch-offs themselves do not control the time of the collapse. More specifically, an intervention that halves their number does not delay it. Instead, the timing of the collapse depends on how the output head is reset at each task, and with the head never reset, the network falls to chance more than ten times sooner. Beyond SGD, under Adam, a return still follows most switch-offs, while most of the layer goes silent. We conclude that, under the benchmark's own optimizer, dead units come and go, and the dead-unit hypothesis describes how a run ends rather than the gradual loss of plasticity that precedes it. By contrast, how the head is reset has a large and, to our knowledge, unreported influence on when the network collapses. Dead units should therefore be followed individually rather than summarized by a count, and the reset of the head varied and reported.
\end{abstract}

\section{Introduction}\label{sec:1}

A network trained on one task after another gets worse at learning new ones. This loss of plasticity
appears in settings where training is carried out on non-stationary data. For example, it occurs in
reinforcement learning, where the data shift as the agent learns (Sokar et al., 2023; Abbas et al.,
2023; Nikishin et al., 2022), and even in supervised learning, where a network trained first on part
of a dataset and then on all of it generalizes worse than one trained on all of it from the start
(Ash \& Adams, 2020; Berariu et al., 2021). On continual ImageNet (Dohare et al., 2024), a
convolutional network is trained on a sequence of 2,000 two-class tasks, with only its output head
reset between them, and its accuracy on new tasks declines.

\begin{figure*}[t]
\centering
\includegraphics[width=\textwidth]{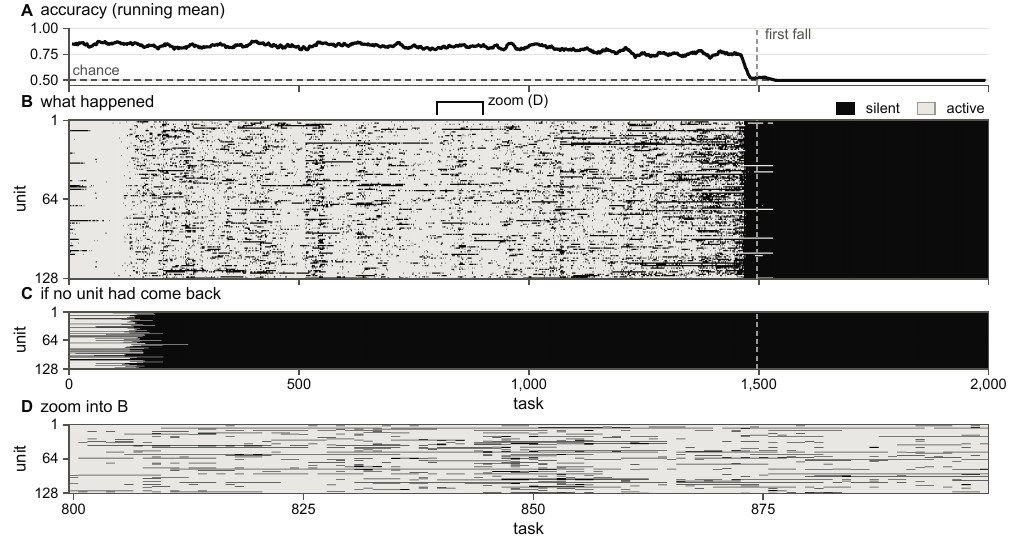}
\caption{\textbf{In one run, units of the last hidden layer repeatedly go silent and come back for well over a thousand tasks before the whole layer goes silent.} A, accuracy (a 20-task running mean); the dashed line marks the run's first fall to chance. B, one row per unit of the last hidden layer and one column per task, dark when the unit is silent at the task's end: it fires on at most 5 of 500 fixed reference images. C, the same run drawn as if no unit had come back: the layer is dark within the first few hundred tasks. D, the hundred tasks of B from task 800 on (the bracket above B), enlarged.}
\label{fig:1}
\end{figure*}

A common hypothesis of why this happens is that units die. The argument is that a ReLU unit that
stops firing receives no gradient, so it stays dead. The network slowly runs out of units that fire,
and remedies reset or recycle them (Dohare et al., 2024; Sokar et al., 2023). On permuted MNIST,
Dohare et al.~(2024) report that the loss of plasticity comes together with dead units, growing
weights and falling rank, whereas for continual ImageNet, they report no measurements of units.

The argument, however, concerns the unit's own weights and leaves open what happens to its inputs,
which keep changing during continual training. Furthermore, dead units are usually counted at one
moment, where a count cannot tell units that stay dead from units that come and go. Where single
units have been followed, some return: within one long training run (Dufort-Labbé et al., 2025), and
across the tasks of permuted MNIST in a public code repository (Mavros \& Kolomvatsos, 2026). We
chose continual ImageNet because remedies are evaluated on it (Dohare et al., 2024; Wang et
al., 2025) and, to our knowledge, no one has followed units on it.

We follow every unit of the last hidden layer, the layer the output head reads, through every task
and inside each one (Figure 1), and we use this record to test what sets the time of the network's
collapse: its switch-offs, the growth of its weights, or the reset of its output head. By a dead
unit we mean, as the literature does, one that has stopped firing (Dohare et al., 2024; Sokar et
al., 2023), and we measure this in two ways. A unit is \emph{silent} when it fires on at most 5 of 500
fixed reference images. It is \emph{strictly dead} when it also fires on none of its task's training
images, so that the task gives its weights no gradient. By the network's \emph{collapse} we mean that its
accuracy drops to about chance level, which is 0.5 on these two-class tasks. Most of our runs use a
build of the benchmark's data that we made when Dohare et al.'s own files could not be downloaded;
we then repeated the original protocol, and the head never reset, on the released data, and we name
the dataset wherever a number differs between the two (Section 2). Under the benchmark's own
optimizer, SGD with momentum, we find the following:

\begin{itemize}
\tightlist
\item
  \textbf{Dead units come and go (Section 3).} Switch-offs cluster at the start of each task, and after
  98\% of them the unit returns within ten tasks (Figure 1B, D; 97.3\% on the released data). Even
  strictly dead units return, more slowly, although we had predicted that they would stay dead.
\item
  \textbf{The network still collapses, and it does so suddenly (Section 4).} Accuracy falls to chance
  with the layer emptied (Figure 1A, B). On our build, this comes near task 1,500, after the layer
  has thinned. On the released data, it comes at tasks 3,972 to 6,177, past the end of Dohare et
  al.'s published curve, at task 2,000, and the layer thins little before it.
\item
  \textbf{Switch-offs do not set the time of the collapse (Section 5).} They grow more frequent as the
  fall nears, but a step-size ramp at the start of each task halves their number without delaying
  the fall, and under weight decay they continue while no run falls in 2,000 tasks.
\item
  \textbf{With any other start of the head that we tried, the network falls to chance hundreds to
  thousands of tasks sooner (Section 5).} Of the four starts, the original protocol's zeroed head
  lets the network last longest: on our build, it falls near task 1,500, against about task 800 with
  a head redrawn at random and task 250 at the latest with a head that is never reset. On both
  datasets, never resetting the head brings the first fall more than ten times sooner than zeroing
  it.
\item
  \textbf{A second network, a second optimizer and fixed inputs (Section 6).} In a standard residual
  network, switch-offs also come in bursts and are mostly followed by a return. Under Adam most
  switch-offs are still followed by a return, while most of the layer goes silent and the network
  keeps learning at a lower accuracy. Under plain SGD, a unit that goes silent while its inputs are
  fixed stays silent for as long as they stay fixed.
\end{itemize}

Several of these results overturned predictions that we had written down before the runs (Appendix
A). We varied the seeds, the rule for counting a return, the scale of the inputs, the version of the
data, the optimizer, the network and the protocol; Table 2 gives the outcome of each. For work on
this benchmark, it follows that dead units should be followed across tasks, and that the reset of the
head, one line of the protocol, should be stated whenever the time of a collapse is reported, since
it changes that time by hundreds to thousands of tasks.

\section{Experimental Setup}\label{sec:2}

\textbf{The benchmark.} Continual ImageNet (Dohare et al., 2024) is a sequence of 2,000 tasks, each
to tell two ImageNet classes apart. A task is 3,000 updates: 1,200 training images, seen 250
times. The network is then scored once on the 100 held-out images of each of its two classes.
Every task is a fresh problem with the same training budget, so a falling score means the
network has got worse at learning.

\textbf{The defaults.} Unless we say otherwise, every run uses the original network (three
convolutional layers, two fully connected hidden layers of 128 ReLU units, and a linear output
head), the original optimizer (SGD with momentum 0.9 and no weight decay) and the original
reset: the head is set to zero at each new task, and nothing else is reset, not even the
optimizer's momentum. The step size is 0.01. It is Dohare et al.'s best step size, and the one
at which their published curve declines; at their step size 0.001, the curve stays flat for
2,000 tasks, in their runs and in ours.

\textbf{The data.} When we began, Dohare et al.'s repository linked their data to a file we could not
download (a public copy has been linked since 26 October 2026). So we built the data ourselves in
the benchmark's layout, from a public copy of the downsampled ImageNet, and wrote our own
implementation of the network, optimizer and protocol, which also records every unit. Results are
from this build, with each color channel standardized, unless a sentence says otherwise. Later we
compared the build with the released files and repeated two experiments on the released data, with
our implementation: ten runs of the original protocol, to task 6,999, and ten with the head never
reset. There our implementation agrees with the published curve (the mean of the authors' 30 runs,
read off their figure): over tasks 1,950 to 1,999, it averages 0.753, where the published mean is
0.740. The two datasets hold the same 1,000 classes and differ in three ways. Our inputs are
centered differently and larger, 3.8 times the released data's by root mean square; ten further runs
use a second scale of ours, {[}0,~1{]}, at 2.0 times. Our images are other renderings of the classes,
and about 54\% are the same photographs, framed differently. Our classes are also numbered
differently, so the tasks pair different classes. On both datasets, units come and go, the network
falls to chance with the layer emptied, and the first fall comes far sooner when the head is never
reset. On the released data, though, the fall comes later, and the layer thins less before it
(Section 4).

\textbf{Following units.} Write \(h_i(x) = \max(0, a_i(x))\) for the output of unit \(i\) of the last
hidden layer on image \(x\), where \(a_i(x) = w_i^\top z(x) + b_i\) is its pre-activation and \(z(x)\)
is the output of the layer below. The head computes the two logits \(W h(x) + c\). We keep a
fixed set \(P\) of 500 reference images. At each \emph{snapshot} we count, for each of the 128 units,
the reference images on which it fires:
\[n_i = \bigl|\{\, x \in P : h_i(x) > 0 \,\}\bigr| .\]
There are 261 snapshots in a task: one after each of its first 250 updates, and one every 250
updates after that.

\begin{definition}[silent, active, working]
At a snapshot, unit \(i\) is \emph{silent} if \(n_i \le 5\) and \emph{active} otherwise. An active unit is \emph{working} unless it fires on nearly every reference image: \(5 < n_i < 495\).
\end{definition}

\begin{definition}[strictly dead]
At the end of a task with training images \(D\), unit \(i\) is \emph{strictly dead} if it is silent and \(h_i(x) = 0\) for all 1,200 images \(x \in D\).
\end{definition}

\begin{definition}[switching off and coming back]
A unit \emph{switches off} when it is working at one snapshot, silent at the next, and silent for the following 1,000 updates, a third of a task; brief flickers do not count. By the \emph{one-snapshot rule}, it has \emph{come back} if it is active at some snapshot within the next ten tasks. By the stricter \emph{task-end rule}, it must be working at the end of its own task or of one of the next ten.
\end{definition}

\begin{definition}[falling to chance, emptying]
Let \(\bar{A}_T\) be the mean test accuracy over the 20 tasks ending with task \(T\). A run \emph{falls to chance} at the first task \(T\) with \(\bar{A}_T < 0.52\), that is, less than 0.02 above the chance level of 0.5; this is its \emph{first fall}. The last hidden layer \emph{empties} at the first task end with 8 or fewer active units, and we call that task end the \emph{emptying}. A run \emph{diverges} when its weights become non-finite.
\end{definition}

\textbf{Two standard properties of gradients.}

\begin{property}[a unit that does not fire gets no gradient]
For the loss \(\ell\) on one training example, the chain rule gives \begin{equation}
\frac{\partial \ell}{\partial w_i} = \frac{\partial \ell}{\partial h_i}\;\mathbf{1}[a_i(x) > 0]\; z(x) ,
\end{equation} and the same factor \(\mathbf{1}[a_i(x) > 0]\) multiplies the gradient of the bias. A unit that fires on none of a task's training images therefore gets no gradient from that task.
\end{property}

Property 1 is the mechanism of the dying ReLU problem (Lu et al., 2020; Douglas \& Yu, 2018) and the
argument behind ``dead units stay dead'' (Dohare et al., 2024; Joudaki et al., 2026). As a statement
about the unit's own weights, it is right. It applies in full to the strictly dead units of
Definition 2; a unit that is only silent may still fire on some training images. But the
pre-activation also changes when \(z(x)\) does, as the layers below are updated, and when \(x\) does, as
a new task brings new images, an exception that Lyle et al.~(2024) also note.

\begin{property}[a zeroed head passes no gradient down]
With the cross-entropy loss, \(p(x)\) the softmax of the logits and \(e_y\) the one-hot label, \begin{equation}
\frac{\partial \ell}{\partial h} = W^\top \bigl(p(x) - e_y\bigr) ,
\end{equation} so a head with \(W = 0\) passes no gradient to the layers below, whatever the images.
\end{property}

A zeroed head is in this state at a task's first update. The head itself does get gradient,
\(\partial \ell / \partial W = (p(x) - e_y)\, h(x)^\top\), grows away from zero, and after that
passes gradient down.

\textbf{The runs.} The original protocol is run 40 times on our build (ten seeds, each run once in
each of four groups of runs), ten times at our second input scale and ten times on the released
data. Each changed setting is run ten times (the head never reset fifteen times, the smaller
step size twice); Appendix C lists the settings. Before each group of runs, we wrote down its
predictions and the rule that scores each one, and we report those that failed beside those that
held: of the 53 predictions for continual ImageNet, 33 held, 13 failed and 7 were unresolved
(Appendix A).

\section{Dead Units Come and Go}\label{sec:3}

The dead-unit hypothesis rests on the claim that a unit that goes silent stays silent. By Property
1, a unit that fires on none of its task's images gets no gradient to its own weights, but its
inputs can still change. We therefore follow each unit after it switches off, through the stretch in
which the network learns well, tasks 0 to 999, under SGD with momentum. The burst and the 98\% below
were scored by rules fixed in advance; the other counts in this section were made after the runs.

\begin{figure}[t]
\centering
\includegraphics[width=\columnwidth]{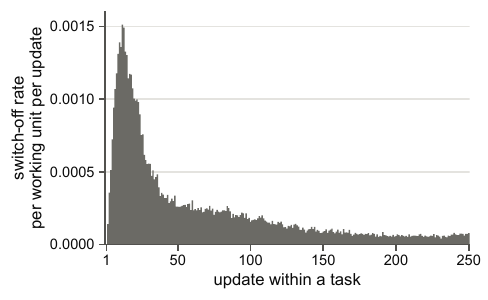}
\caption{\textbf{Units switch off in a burst as each task begins.} The switch-off rate per working unit at each of a task's first 250 updates, of 3,000, pooled over tasks 0 to 999 of ten runs. The rate peaks at update 12.}
\label{fig:2}
\end{figure}

\textbf{Switch-offs come in a burst at the start of each task (Figure 2).} A task's first 250 updates,
the first twelfth of a task, hold 86\% of its switch-offs; even timing would give 8.3\%. Over the
first 50 updates, the switch-off rate (switch-offs per working unit per update) is 30 to 100 times
the rate over the remaining 2,950, in every run. Almost nothing switches off at a task's first
update, when the zeroed head sends no gradient into the layer (Property 2); the rate climbs as the
head grows from zero, and then falls away. The burst is in every run at two of Dohare et al.'s step
sizes, at both input scales of our build and on the released data (Table 2 summarizes what else we
varied).

\begin{figure}[t]
\centering
\includegraphics[width=\columnwidth]{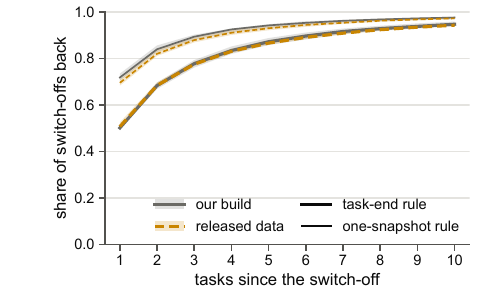}
\caption{\textbf{Nearly all switch-offs are followed by a return within ten tasks, on our build and on the released data.} The share of switch-offs back within k tasks, by the one-snapshot rule (thin) and by the stricter task-end rule (bold). Lines are medians of ten runs; the bands, from the lowest run to the highest, are narrow.}
\label{fig:3}
\end{figure}

\textbf{Nearly all of them come back within ten tasks (Figure 3).} By the one-snapshot rule, 98\% of
switch-offs are back within ten tasks. By the stricter task-end rule, 94 to 95\% are, and about
half are back by the end of the very next task. On the released data, the two rules give 97.3\%
and 94.3\%. These are shares of switch-offs, not of units: a unit that switches off often is
counted each time. Given longer, almost every one returns: of the 309,400 switch-offs in tasks 0
to 999 of the 40 runs, 4 never come back before the run's end.

\textbf{Even units that get no gradient come back.} A strictly dead unit is the textbook dead unit: its
task gives its weights no gradient (Property 1). Such units are few while the network learns well, a
median of 3.5 of the 128 at task 500. We had predicted that they would stay dead, namely that at
least 0.8 of the units strictly dead at task 500 would still be strictly dead at task 1,000, and the
prediction failed. A unit found strictly dead at a task's end is active again ten tasks later in 27
to 31\% of cases, and a hundred tasks later in 61 to 71\% (medians of runs; 28.0\% and 68.9\% on the
released data). Each share is a look at one later moment, a harder test than the one-snapshot rule,
which accepts any snapshot in between. Such a unit's own weights get no gradient, so what brings it
back is a change in its inputs: the layers below keep learning, and each task brings new images. The
argument that dead units stay dead assumes that these inputs are fixed.

\textbf{Units that come back often switch off again.} Each unit switches off about 59 times per 1,000
tasks, and a unit that has come back is off again within ten tasks in 58\% of cases (Appendix B).

Under SGD with momentum, the last hidden layer is turning over, not wearing out, and a count of
silent units at one moment cannot tell the two apart. Near the end of a run, switch-offs become more
frequent and the share followed by a return within ten tasks declines slightly (Appendix B), and
then the layer empties.

\section{The Network Still Falls to Chance, and the Fall Is Sudden}\label{sec:4}

After more than a thousand tasks, the network collapses, and at that point the layer the output head
reads is empty or nearly so, as the dead-unit hypothesis expects. The hypothesis does not anticipate
how fast this happens: in most runs, the layer goes from half its level or more to empty, or nearly,
within a task or two. On the released data, the falls were scored by rules fixed before the runs; on
both datasets, the counts of units around the falls were made afterwards.

\begin{figure}[t]
\centering
\includegraphics[width=\columnwidth]{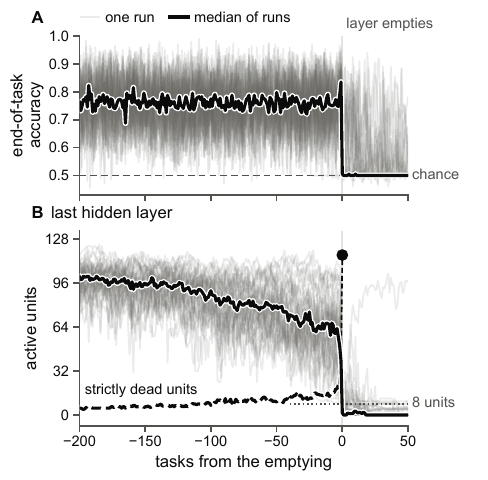}
\caption{\textbf{On our build, the last hidden layer thins and then empties, and accuracy falls to chance with it.} The 40 runs, lined up at the emptying: the first task end with 8 or fewer active units. A, accuracy at the end of each task. B, active units and, dashed, strictly dead units (Definitions 1 and 2); the dot is the median count of strictly dead units at the emptying, 116.5 of 128. Faint lines are runs, and bold lines are medians.}
\label{fig:4}
\end{figure}

\textbf{On our build, nearly every run falls to chance within 2,000 tasks.} Of the 40 runs, 39 collapse:
38 fall to chance, between tasks 1,238 and 1,801, and one drops suddenly to a level just above
chance. The remaining run declines without a sudden drop (Appendix G). Every run learns well for
over a thousand tasks first, so the collapse is not an early failure caused by the step size. With
inputs in {[}0,~1{]}, the falls come later, between tasks 1,956 and 2,404.

\textbf{On our build, accuracy holds while the layer thins, and falls when it empties (Figure 4).} With
the 40 runs aligned at the emptying, the median count of active units goes from 94 to 60 over the
200 tasks before it, while accuracy stays between 0.755 and 0.761. One task before the emptying a
median of 39.5 units are still active, and that task is learned well, at 0.835. At the emptying,
accuracy is 0.505, and a median of 116.5 of the 128 units are strictly dead.

\begin{figure*}[t]
\centering
\includegraphics[width=\textwidth]{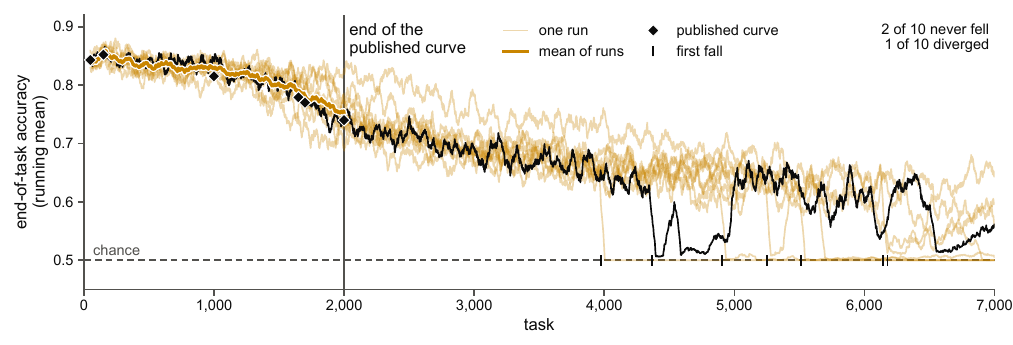}
\caption{\textbf{On the data released by Dohare et al.~(2024), our implementation follows their published curve to its end at task 2,000 and keeps declining, and seven of ten runs then fall to chance.} Faint lines are our ten runs, and the bold line is their mean to task 1,999. Diamonds are six values of the published curve: the mean of the authors' 30 runs, read off their figure. From task 950, our mean is 0.012 to 0.013 above it. Ticks mark each run's first fall to chance. Two runs had not fallen by task 6,999, and one diverged before any fall. The run drawn in black falls at task 4,364 and is back above the 0.52 line in 2,208 of the 2,616 20-task windows that follow.}
\label{fig:5}
\end{figure*}

\textbf{On the released data, the fall comes later, past the end of the curve published by Dohare et al.
(2024), with most of the layer still active shortly before (Figure 5).} The published curve stops
at task 2,000. Up to that task, our implementation agrees with it on the same data, and past it, its
accuracy keeps declining. Seven of the ten runs then fall to chance, at tasks 3,972 to 6,177; one
diverges; and two have done neither by task 6,999. Even after this long decline, over the 200 tasks
before the emptying, a median of 91.7 to 102.1 of the layer's 128 units are still active in the
seven runs that fall, and few are strictly dead. In five of the seven, the layer then goes from
75--108 active units to 0--6 within one task (Appendix G). Wang et al.~(2025) have run this network
past task 2,000, and Velarde et al.~(2026) write that conventional SGD, with momentum, stops
learning after about 2,000 tasks; we add how single runs fall on the released data, with the
original units and loss (Section 7).

After a first fall, in some runs the layer regains active units or accuracy rises above the 0.52
line again for a time (Appendix G).

The network thus ends where the dead-unit hypothesis says it should, with an emptied layer. The
hypothesis does not say what brings the collapse on, or when it comes: near task 1,500 on our
build, and thousands of tasks later on the released data.

\section{When the Network Collapses Depends on How the Output Head Is Reset}\label{sec:5}

Units switch off thousands of times before the layer empties. If these switch-offs caused the
collapse, as the dead-unit hypothesis would suggest and as we had predicted, fewer of them should
mean a later fall, and we test this first. We then test the two other accounts of lost plasticity
that this benchmark lets us test by changing one thing in its protocol: the moment of the task
change (Ash \& Adams, 2020; Nikishin et al., 2022), which here is the reset of the output head, the
one thing the protocol resets between tasks, and the growth of the weights (Lyle et al., 2024).
Where a comparison here was a test fixed in advance, we say so; the others were observed after the
runs.

\begin{figure}[t]
\centering
\includegraphics[width=\columnwidth]{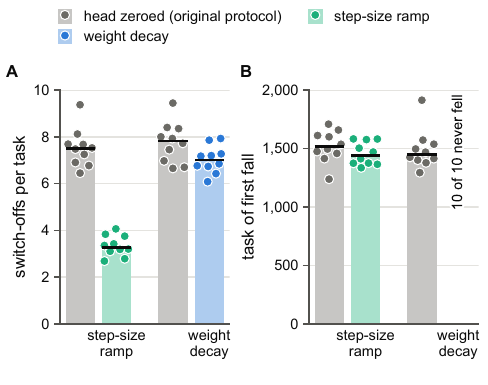}
\caption{\textbf{Halving the switch-offs does not delay the first fall, and weight decay prevents the fall for 2,000 tasks without stopping them.} A, switch-offs per task over tasks 0 to 999. B, each run's first fall; with weight decay, none of the ten runs fell. Each change is drawn beside the ten runs of the original protocol that were run with it; bars are medians and dots are runs. One run of the original protocol does not fall and is drawn at task 1,913, where its accuracy drops suddenly (Appendix G).}
\label{fig:6}
\end{figure}

\textbf{Switch-offs go with the collapse but do not move it (Figure 6).} As a run nears its emptying,
units switch off more often: 8.25 times a task over the 500 to 301 tasks before it, and 22.07 over
the 100 to 11 before (medians of runs, counted from task 1,000 on). Within a group of ten runs, too,
those with more switch-offs not back within ten tasks tend to fall sooner (Appendix F).

Reducing their number, however, does not delay the fall. A step-size ramp over each task's first 250
updates halves the switch-offs (3.28 a task, against 7.50 in its control runs, the runs of the
original protocol in the same group), and we had initially predicted that it would delay the fall.
The test fixed in advance pairs each run under the ramp with the run of the same seed without it,
and it finds no delay: the sudden drop in accuracy comes later under the ramp in four of the ten
pairs, and the median paired difference is \(-126\) tasks (earlier under the ramp), with a 99\%
interval from \(-225\) to \(+163\) that includes zero and excludes the predicted delay of 200 tasks or
more (Appendix F gives the rule that dates the drop, and what else the ramp changes). Weight decay
(strength 1e-5) provides the complementary test, also fixed in advance. Under it, units keep
switching off, still in bursts at the start of each task: 7.01 a task, against 7.83 in its control
runs. Yet none of the ten runs falls to chance in 2,000 tasks, and over tasks 1,500 to 1,999, when
the runs without it are at chance, their accuracy is 0.873. That weight decay keeps plasticity on
this benchmark is Dohare et al.'s (2024) own result. Figure 6 adds that it does not work by stopping
the switch-offs.

\begin{table}[t]
\caption{First falls to chance under four ways of starting the head, on our build and, for two of them, on the released data. Nothing else in the network is reset in any of them. With the head zeroed, 38 of the 40 runs fall on our build and 7 of the 10 on the released data. With the head trained alone first, 8 of the 10 runs fall to chance and 2 diverge first.}
\label{tab:1}
\centering\small\setlength{\tabcolsep}{4pt}
\begin{tabular}{@{}>{\raggedright\arraybackslash}p{0.580\columnwidth}>{\raggedright\arraybackslash}p{0.080\columnwidth}>{\raggedright\arraybackslash}p{0.240\columnwidth}@{}}
\toprule
\textbf{the head at each new task} & \textbf{runs} & \textbf{first falls, by task} \\
\midrule
zeroed (the original protocol) & 40 & 1,238--1,801 \\
redrawn at random & 10 & 481--1,109 \\
trained alone for a task's first 250 updates & 10 & 204--704 \\
never reset & 15 & 48--250 \\
released data: zeroed & 10 & 3,972--6,177 \\
released data: never reset & 10 & 98--454 \\
\bottomrule
\end{tabular}
\end{table}

\textbf{How the head starts each task changes the time of the first fall by hundreds to over a thousand
tasks (Table 1, Figure 7).} The four settings differ only in how the head starts each task. With
the head zeroed, as in the original protocol, the network falls to chance near task 1,500. With the
head redrawn at random at each task, it falls near task 800; with the head trained alone for a
task's first 250 updates, at tasks 204 to 704; and with the head never reset, within 250 tasks.
Every run of the three other settings falls, or in two cases diverges, before any zeroed-head run
falls.

\begin{figure*}[t]
\centering
\includegraphics[width=\textwidth]{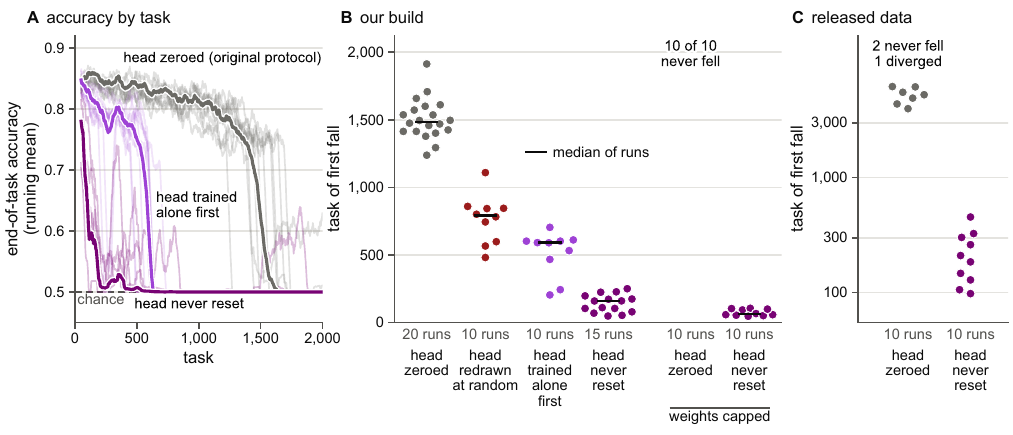}
\caption{\textbf{Under each of the other starts of the head that we tried, the first fall comes earlier than under the zeroed head.} A, accuracy by task on our build under three of the settings (runs faint, medians bold). B, each run's first fall on our build; short lines are medians, and left-right position within a column means nothing. One zeroed-head run does not fall and is drawn at task 1,913, where its accuracy drops suddenly, and two runs with the head trained alone first diverge shortly before the mark drawn for them. In the last two columns, the weights below the head are capped at their starting size; the first of the two is written, not drawn, because none of its ten runs fell. C, the released data: each run's first fall to chance, on a log axis. There, with the head zeroed, two runs had not fallen by task 6,999 and one diverged before any fall.}
\label{fig:7}
\end{figure*}

\textbf{Of the four starts, zeroing the head gives the latest fall.} A freshly initialized random head
would seem a neutral choice, and training the head alone first is the practice recommended before
fine-tuning (Kumar et al., 2022). Under both, the network falls earlier than under the zeroed head.
The random head was run as a test: beforehand we gave about even odds that the network would fall
sooner under it than under the zeroed head, and it did, in all ten runs. The head trained alone
first overturned a prediction of ours: we had expected it to delay the fall.

\textbf{On the released data, too, a head that is never reset brings a far earlier first fall (Figure
7C).} There, as we had predicted, all ten runs with the head never reset first fall to chance at
tasks 98 to 454; with the head zeroed, no run falls before task 3,972. On both datasets, the median
first fall comes more than ten times sooner with the head never reset than with the head zeroed
(Appendix F).

\textbf{Capping the weights does not remove the head's effect.} If growing weights bring the collapse on,
the head could matter only by making them grow faster, and holding the weights down should then
remove its effect. So, in two tests fixed in advance, we rescaled every layer below the head to its
initial norm after each update whenever its norm had grown past it; we call this the cap. With the
head zeroed, none of the ten capped runs falls in 2,000 tasks, as none does under weight decay. With
the head never reset, all ten capped runs still fall, by task 105 (Figure 7B). The same cap thus
removes the fall under one start of the head and leaves it in place under the other, so the head's
effect is not carried by the size of the weights below it. (The capped network differs from the
original as a learner in other ways; Appendix F.)

Under the three starts with an earlier fall, the head is not zero when the layers below take their
first update of a task. By Property 2, a zeroed head sends no gradient below at that update, and a
head that is not zero does. Why that should matter so much is an open question (Section 8). Under
two of these starts, strictly dead units also pile up (Appendix F). With the head never reset, the
working units of the layer decline from the first tasks on (Figure 11), so the pile-up that a
zeroed-head run shows only as it nears its end is present from the start. With the head trained
alone first, more units are strictly dead early in the run than under the zeroed head, and the fall
comes sooner.

On this benchmark, then, the time of the collapse depends on a choice in the protocol, how the head
starts each task, and, with the head zeroed, on whether the weights are kept from growing, while
changing how many units switch off does not delay it.

\section{Varying the Network, the Optimizer and a Unit's Inputs}\label{sec:6}

Table 2 summarizes what we varied and the outcome of each variation, and Appendix C lists every
setting we ran on continual ImageNet.

\begin{table*}[t]
\caption{What we varied and what each variation showed. Unless a row says otherwise, the optimizer is SGD with momentum.}
\label{tab:2}
\centering\small
\begin{tabular}{@{}>{\raggedright\arraybackslash}p{0.130\textwidth}>{\raggedright\arraybackslash}p{0.390\textwidth}>{\raggedright\arraybackslash}p{0.420\textwidth}@{}}
\toprule
\textbf{where a result could come from} & \textbf{what we varied} & \textbf{what it showed} \\
\midrule
chance & ten seeds per setting; 40 runs of the original protocol & the bursts and the returns in every run \\
the measurement & three rules for a return; strictly dead units & 94 to 98\% of switch-offs back within ten tasks under every rule; strictly dead units active again 100 tasks later in 61 to 71\% of cases \\
the data & two input scales of our build; the released data & the same bursts and returns; the fall at different times \\
the optimizer & a second step size of SGD with momentum (two runs); Adam at step size 0.0001, picked by early accuracy on a four-point pilot & the same under SGD with momentum; under Adam the same bursts, but most of the layer goes silent and accuracy declines \\
the network & a ResNet-20 with batch normalization & bursts, at lower rates; returns per switch-off, not for the layer \\
the protocol & four ways of starting the head; a step-size ramp; weight decay; a cap on the weights & the time of the fall depends on the head and on the size of the weights; halving the switch-offs does not delay it \\
a unit's inputs & Dohare et al.'s regression task, where a first-layer unit's inputs are fixed (plain SGD at batch size one) & a unit that goes silent there does not come back while they stay fixed \\
\bottomrule
\end{tabular}
\end{table*}

\textbf{A standard residual network (ResNet-20, with batch normalization) shows the same switching off and
coming back.} The units we follow there are channels. At the ReLU layer chosen in advance as
primary, the one inside the last block, too few channels switch off to test. At the two secondary
ReLU layers, also chosen in advance, channels switch off as each task begins, less often than in the
original network, and a return follows 0.88 to 0.89 of switch-offs within ten tasks. Strictly dead
channels are active again a hundred tasks later in 2 to 12\% of cases. Late in the run, an inner layer
goes silent while the head still reads 61 to 64 working channels through the shortcut, and no run
falls to chance in 2,000 tasks (Appendix D).

\textbf{Under Adam most switch-offs are still followed by a return, but a silent majority forms as well.}
We ran Adam at step size 0.0001, picked by early accuracy on a four-point pilot, with the head
zeroed as before. Units still switch off in bursts, and 0.846 of switch-offs are back within ten
tasks (0.772 by the task-end rule). These shares count switch-offs, which only working units
produce, so they describe the units that keep cycling. The layer as a whole is counted separately:
within a few hundred tasks, most of it is silent at a task's end, and a unit found strictly dead is
active again a hundred tasks later in 0.059 of cases, where under SGD with momentum the share is
0.667 (both pooled over ten runs). We had predicted that no such pool of silent units would form.
The network keeps learning, at a lower accuracy: it scores 0.837 over tasks 0 to 49 and 0.720 over
tasks 950 to 999, two runs fall to chance and recover, and none of the ten ends at chance by task
1,999. Under Adam, then, a layer at 8 or fewer active units does not mark a fall, and the order ``the
layer empties, then the network falls'' is one we state for SGD with momentum only (Appendix I).
Changing inputs alone also do not explain the returns of Section 3, since under Adam the tasks
change as well.

\textbf{A unit whose inputs are fixed does not come back while they stay fixed.} On Dohare et al.'s
slowly changing regression task, under plain SGD at batch size one, a first-layer unit that goes
silent between two changes of the task does not fire again before the next change. It gets no
gradient (Property 1), and its inputs are fixed (Appendix E). This is the setting in which the
argument that dead units stay dead applies as stated. On continual ImageNet, by contrast, a dead
unit's inputs keep changing (Section 3).

The dead-unit hypothesis thus holds where a unit's inputs stand still, and under SGD with
momentum it describes the end of a run rather than the thousand tasks or more that precede it.

\section{Related Work}\label{sec:7}

\textbf{The dead-unit hypothesis.} According to this hypothesis, units die and stay dead, and
remedies reset or recycle them. Dohare et al.~(2024) show loss of plasticity on continual
ImageNet and other benchmarks, and on permuted MNIST they report dead units, growing weights and
falling rank alongside it. Their remedy, continual backprop, keeps reinitializing a small share
of low-utility units (Dohare et al., 2021; 2024). Sokar et al.~(2023) find that dormant units in
deep reinforcement learning grow in number, and recycle them.

\textbf{Competing accounts.} Several other accounts of lost plasticity have been proposed: growing
weights and a shrinking effective step size (Lyle et al., 2024), falling rank and shifting
pre-activations (Lyle et al., 2023), both of which we measure (Appendices A and F), and curvature
(Lewandowski et al., 2023). Lewandowski et al.~show that dormancy, weight growth and rank each fail
as explanations in some setting. Their case against dormancy as the explanation comes from
counterexamples on a label-shuffled MNIST subset; ours comes from continual ImageNet under SGD with
momentum, unit by unit, and points the same way (Sections 3 and 5). We do not test curvature. Weight
regularization keeps plasticity on this benchmark or a version of it (Dohare et al., 2024; Wang et
al., 2025; Hernandez Garcia, 2026), and it does here too, in all ten runs for 2,000 tasks. We add
that units keep switching off under it at nearly the same rate (Section 5).

\textbf{Unit-level measurements and long runs.} Most earlier work counts dead or dormant units at given
times, and few studies follow individual units. Sokar et al.~(2023) count dormant units over
training, mostly with Adam. Dufort-Labbé et al.~(2025) follow dead units within one training run,
with no change of task, and find that some revive under SGD with momentum and almost none under
Adam. Our runs agree with both in direction: under Adam most of the layer goes silent, and strictly
dead units are active again far more often under SGD with momentum than under Adam (Section 6). In a
public code repository, Mavros and Kolomvatsos (2026) follow units across the tasks of permuted
MNIST under SGD with momentum, and report that dead units come back on their own, at rates close to
ours within ten tasks when their counts and ours are computed by the same rule (Appendix H). In
theory, Joudaki et al.~(2026) settle whether a dead unit stays dead for one case, a unit that is
dead on every input it will meet: under SGD such a unit keeps its incoming weights fixed, which is
Property 1 for the whole input set. A unit that is dead on today's inputs and then meets new ones
lies outside their result. Our results cover both cases: on the regression task, a unit whose inputs
are fixed stays dead, and on continual ImageNet, under SGD with momentum, units whose inputs keep
changing come back. Long runs of this benchmark exist too. Wang et al.~(2025) ran this network to
5,000 tasks with ELU units and a squared-error loss, and their mean accuracy ends at chance. Velarde
et al.~(2026), who also train with momentum, write that ``conventional SGD stops learning after
approximately 2,000 tasks''. We contribute the falls run by run, with the original ReLU units and
cross-entropy loss, on the released data (Section 4). One run of Wang et al., with ReLU units and
cross-entropy (their Fig. 4d, read off the figure), declines without reaching chance; its inputs and
initialization are not stated, and we neither reproduce nor refute it (Appendix H).

\textbf{The task boundary and the output head.} It is known that what happens as the data change affects
later learning: warm starts hurt generalization (Ash \& Adams, 2020; Berariu et al., 2021), and
resetting the last layers helps in reinforcement learning (Nikishin et al., 2022). Kumar et al.
(2022) recommend training the head alone before fine-tuning a pretrained network, because a random
head's gradients distort the pretrained features; their experiments compare it with a random head,
and their theory treats a zero head the same way. In our setting, with no pretraining and thousands
of tasks, the network instead falls latest with the head zeroed and early with the head trained
alone first; the reason for this difference is an open question (Section 8). Dohare (2026) notes
that zeroing the head is ``not ideal for studying plasticity''. We found no paper that varies how the
head starts at each task of a continual benchmark; we vary it across four settings.

\section{Discussion}\label{sec:8}

\textbf{Why resets can still work.} Continual backprop keeps plasticity on this benchmark (Dohare et
al., 2024), for a reason this paper leaves open; we did not run it. We offer two readings, both
untested. Its resets bring small, fresh weights, and with the head zeroed, keeping the weights
from growing removes the fall through task 2,000 here. A reset can also refill the layer once it
has emptied, which in most runs the layer does not do by itself.

\textbf{Open questions and future directions.} The first is why the start of the head matters so much.
Our reading, which the runs do not test, is that a head that sends gradient into the rest of the
network from a task's first update brings the fall forward. A head that is not zeroed differs from a
zeroed one in its size, that is, the norm of its weights, and in its direction, that is, what the
weights encode: a random draw, the previous task's solution, or a first fit to the new task. No two
of our settings differ in only one of the two, so the runs cannot say which matters, and the reading
does not explain the order of the four settings. We also do not know what happens in the last task
before the layer empties, which on both datasets is learned better than the tasks before it, or why
the fall comes later on the released data and the layer thins less there first. Nor do the runs show
why strictly dead units return so much less often under Adam than under SGD with momentum, since the
optimizer, the step size and the size of the head all differ between the two sets of runs (Appendix
J describes where such units sit under each optimizer and gives no reason). Finally, it is open
whether the slow decline and the fall are two stages of one process or two different things. These
questions are topics for future research.

\textbf{Limitations.} We study one benchmark and its protocol, and the returns are shown for one layer,
the last hidden one. The main results are under SGD with momentum; the Adam results are for one step
size, 0.0001, picked by early accuracy on a four-point pilot. Most runs use our build. On the
released data, we ran two settings with our implementation, not the authors' code: the other two head
settings, the step-size ramp, the weight controls and Adam were not run there, and the first falls
with the head never reset were followed for only 100 tasks. The released data differ from our build
in three ways at once (the centering and scale of the inputs, the images and the class numbering),
so we cannot say which of them makes the fall come later there. In Section 5, the claim about
switch-offs rests on two tests, the step-size ramp and weight decay, and only the first has a
confound: under the ramp, the last hidden layer's weights also grow 14\% faster, which could bring the
fall forward. To hide a delay, though, that change would have to cancel the effect of removing half
the switch-offs, and the weight-decay test does not involve the ramp. Weight decay and the cap
remove the fall for the 2,000 tasks we ran and may only delay it beyond that. The random head uses
one initializer. Finally, we did not measure redundancy among units (Velarde et al., 2026) or the
numerical precision of the loss (Prieto et al., 2025), two other mechanisms proposed for why
learning stops.

\textbf{Recommendations.} For work on this benchmark, we first recommend following units over time. A
count at one moment would have missed both the turnover under SGD with momentum (Section 3) and,
under Adam, the returns that continue while most of the layer is silent (Section 6). Second, we
suggest treating how the head is reset as part of the method and reporting it, together with the
scale of the inputs, alongside the time at which a network fails. On our build, the first fall comes
hundreds to over a thousand tasks earlier under the other starts of the head, and on the released
data thousands of tasks earlier with the head never reset; on our build, the scale and centering of
the inputs alone change it by hundreds of tasks (Section 4). Third, it is worth looking past task
2,000, where Dohare et al.'s published curve ends, since on the released data the fall comes well
after that task; studying it takes longer runs, or a setting such as our build, where it comes
sooner.

\label{endofmain}

\section*{Impact Statement}

This paper presents work whose goal is to advance the field of Machine Learning. There are many
potential societal consequences of our work, none which we feel must be specifically highlighted
here.

\section*{AI Use Statement}

Generative AI tools assisted in the preparation of this work; the authors take full responsibility
for the content.

\section*{References}

\par\noindent\hangindent=1em\hangafter=1 Abbas, Z., Zhao, R., Modayil, J., White, A., and Machado, M. C. Loss of plasticity in continual deep reinforcement learning. In \emph{Proceedings of The 2nd Conference on Lifelong Learning Agents}, volume 232 of \emph{Proceedings of Machine Learning Research}, pp.~620--636. PMLR, 2023.\par\vspace{3pt}

\par\noindent\hangindent=1em\hangafter=1 Ash, J. T. and Adams, R. P. On warm-starting neural network training. In \emph{Advances in Neural Information Processing Systems}, volume 33, pp.~3884--3894. Curran Associates, Inc., 2020.\par\vspace{3pt}

\par\noindent\hangindent=1em\hangafter=1 Berariu, T., Czarnecki, W., De, S., Bornschein, J., Smith, S., Pascanu, R., and Clopath, C. A study on the plasticity of neural networks. arXiv:2106.00042, 2021.\par\vspace{3pt}

\par\noindent\hangindent=1em\hangafter=1 Dohare, S. \emph{Learning Forever using Artificial Neural Networks}. PhD thesis, University of Alberta, 2026.\par\vspace{3pt}

\par\noindent\hangindent=1em\hangafter=1 Dohare, S., Hernandez-Garcia, J. F., Lan, Q., Rahman, P., Mahmood, A. R., and Sutton, R. S. Loss of plasticity in deep continual learning. \emph{Nature}, 632(8026):768--774, 2024.\par\vspace{3pt}

\par\noindent\hangindent=1em\hangafter=1 Dohare, S., Sutton, R. S., and Mahmood, A. R. Continual backprop: Stochastic gradient descent with persistent randomness. arXiv:2108.06325, 2021.\par\vspace{3pt}

\par\noindent\hangindent=1em\hangafter=1 Douglas, S. C. and Yu, J. Why ReLU units sometimes die: Analysis of single-unit error backpropagation in neural networks. In \emph{2018 52nd Asilomar Conference on Signals, Systems, and Computers}, pp.~864--868. IEEE, 2018.\par\vspace{3pt}

\par\noindent\hangindent=1em\hangafter=1 Dufort-Labbé, S., D'Oro, P., Nikishin, E., Rish, I., Pascanu, R., Bacon, P.-L., and Baratin, A. Maxwell's demon at work: Efficient pruning by leveraging saturation of neurons. \emph{Transactions on Machine Learning Research}, 2025.\par\vspace{3pt}

\par\noindent\hangindent=1em\hangafter=1 Hernandez Garcia, J. F. \emph{Selective Reinitialization Algorithms for Preventing Plasticity Loss in Artificial Neural Networks}. PhD thesis, University of Alberta, 2026.\par\vspace{3pt}

\par\noindent\hangindent=1em\hangafter=1 Joudaki, A., Lanzillotta, G., Samragh Razlighi, M., Mirzadeh, I., Alizadeh, K., Hofmann, T., Farajtabar, M., and Faghri, F. Barriers for learning in an evolving world: Mathematical understanding of loss of plasticity. In \emph{International Conference on Learning Representations}, pp.~48999--49027, 2026.\par\vspace{3pt}

\par\noindent\hangindent=1em\hangafter=1 Kumar, A., Raghunathan, A., Jones, R., Ma, T., and Liang, P. Fine-tuning can distort pretrained features and underperform out-of-distribution. In \emph{International Conference on Learning Representations}, 2022.\par\vspace{3pt}

\par\noindent\hangindent=1em\hangafter=1 Lewandowski, A., Tanaka, H., Schuurmans, D., and Machado, M. C. Directions of curvature as an explanation for loss of plasticity. arXiv:2312.00246, 2023.\par\vspace{3pt}

\par\noindent\hangindent=1em\hangafter=1 Lu, L., Shin, Y., Su, Y., and Karniadakis, G. E. Dying ReLU and initialization: Theory and numerical examples. \emph{Communications in Computational Physics}, 28(5):1671--1706, 2020.\par\vspace{3pt}

\par\noindent\hangindent=1em\hangafter=1 Lyle, C., Zheng, Z., Khetarpal, K., van Hasselt, H., Pascanu, R., Martens, J., and Dabney, W. Disentangling the causes of plasticity loss in neural networks. In \emph{Proceedings of The 3rd Conference on Lifelong Learning Agents}, volume 274 of \emph{Proceedings of Machine Learning Research}, pp.~750--783. PMLR, 2024.\par\vspace{3pt}

\par\noindent\hangindent=1em\hangafter=1 Lyle, C., Zheng, Z., Nikishin, E., Avila Pires, B., Pascanu, R., and Dabney, W. Understanding plasticity in neural networks. In \emph{Proceedings of the 40th International Conference on Machine Learning}, volume 202 of \emph{Proceedings of Machine Learning Research}, pp.~23190--23211. PMLR, 2023.\par\vspace{3pt}

\par\noindent\hangindent=1em\hangafter=1 Mavros, N. and Kolomvatsos, K. neuron-death. Code repository, https://github.com/mavroul1s/neuron-death, 2026.\par\vspace{3pt}

\par\noindent\hangindent=1em\hangafter=1 Nikishin, E., Schwarzer, M., D'Oro, P., Bacon, P.-L., and Courville, A. The primacy bias in deep reinforcement learning. In \emph{Proceedings of the 39th International Conference on Machine Learning}, volume 162 of \emph{Proceedings of Machine Learning Research}, pp.~16828--16847. PMLR, 2022.\par\vspace{3pt}

\par\noindent\hangindent=1em\hangafter=1 Prieto, L., Barsbey, M., Mediano, P. A. M., and Birdal, T. Grokking at the edge of numerical stability. In \emph{International Conference on Learning Representations}, pp.~81151--81168, 2025.\par\vspace{3pt}

\par\noindent\hangindent=1em\hangafter=1 Sokar, G., Agarwal, R., Castro, P. S., and Evci, U. The dormant neuron phenomenon in deep reinforcement learning. In \emph{Proceedings of the 40th International Conference on Machine Learning}, volume 202 of \emph{Proceedings of Machine Learning Research}, pp.~32145--32168. PMLR, 2023.\par\vspace{3pt}

\par\noindent\hangindent=1em\hangafter=1 Velarde, O. M., Parra, L. C., Hashemi, A., and Makse, H. A. Emergence of fibrations, compression, and symmetry breaking in artificial neural networks. arXiv:2609.01768, 2026.\par\vspace{3pt}

\par\noindent\hangindent=1em\hangafter=1 Wang, H. A., Dai, W. P., Zhang, J., Ma, J., Huang, M., and Yu, Y. The dual nature of plasticity loss in deep continual learning: Dissection and mitigation. In \emph{Advances in Neural Information Processing Systems}, volume 38. Curran Associates, Inc., 2025.\par\vspace{3pt}

\newpage
\appendix
\onecolumn
\raggedbottom
\emergencystretch=1.5em

\section{Predictions Written Down Before Each Group of Runs}\label{app:A}

Before each group of runs we froze a file that states what the group tests, the rule that
decides each prediction, and the prediction itself. The files are in our own repository, not in
a public registry. Table 3 lists every such prediction for the
groups on continual ImageNet, in the order the groups ran, with its outcome by the frozen
rule: \emph{held}, \emph{failed}, or \emph{unresolved} where the rule gave no verdict or the record reads the
result as uninformative (too few events to test, a check that failed, or a value between the
rule's bands). Where a file states odds, the row gives them. Where a group chose its
step size by a pilot, the file predicts the choice, and those rows are in the table too. In the
table, the \emph{burst ratio} is the switch-off rate over a task's first 50 updates divided by the
rate over the remaining 2,950 (Section 3), and a \emph{cliff} is a sudden drop in accuracy, dated by
the cliff rule of Appendix F. A star marks the rows that the main text names.

Of the 53 rows, 33 held, 13 failed and 7 were unresolved; four of the rows predict a pilot's choice
of step size (1 held, 3 failed), and four were scored after a logged deviation (1 held, 3 failed).
The earlier groups, on the regression task of Appendix E, had 34 predictions more (20 held, 13
failed, 1 unresolved).

\par\addvspace{\intextsep}\noindent\begin{minipage}{\dimexpr 0.960\textwidth+2\tabcolsep\relax}\captionof{table}{Every prediction written down before the groups of runs on continual ImageNet, and what happened. Bold lines name the groups, in the order they ran, and a star marks the rows that the main text names. † The four rows of this group were scored although a check frozen with the group had failed. The check asked that the group's ten runs of the original protocol match the first group's runs of the same seeds in accuracy: within 0.02 over tasks 0 to 199, and within 0.03 over tasks 1,000 to 1,199. All ten matched over the first stretch, and three missed over the second, by 0.034 to 0.056. The failure was logged as a deviation, and the rows keep the verdict of record.}\label{tab:3}\end{minipage}\par\nopagebreak\vspace{-0.6\baselineskip}
{\small\setlength{\LTleft}{0pt}\setlength{\LTright}{0pt}
\begin{longtable}{@{}>{\raggedright\arraybackslash}p{0.600\textwidth}>{\raggedright\arraybackslash}p{0.360\textwidth}@{}}
\toprule
\textbf{what was predicted} & \textbf{outcome} \\
\midrule
\endfirsthead
\multicolumn{2}{@{}l}{\small\textit{Table 3, continued.}}\\
\toprule
\textbf{what was predicted} & \textbf{outcome} \\
\midrule
\endhead
\bottomrule
\endfoot
\bottomrule
\endlastfoot
\multicolumn{2}{@{}l}{\textbf{The original protocol}}\\*
\addlinespace[1pt]
Accuracy falls by 0.05 or more from tasks 0--49 to tasks 1,950--1,999, in 8 or more of 10 runs & held, by a fall to chance and not by a gradual decline \\
\addlinespace[1.5pt]
Switch-offs in the last hidden layer come in bursts as each task begins (a median burst ratio of 10 or more, and 3 or more in 8 of 10 runs) & held \\
\addlinespace[1.5pt]
The count of working units in the last hidden layer shrinks as plasticity is lost (in 9 of 10 runs, by a mean of 10 units or more) & held; the shrinking comes with the fall, not as a slow loss \\
\addlinespace[1.5pt]
\(\star\) Units strictly dead at task 500 are still strictly dead at task 1,000 (a share of 0.8 or more) & failed \\
\addlinespace[1.5pt]
Units strictly dead at task 1,000 are still strictly dead at task 1,500 (a share of 0.8 or more) & unresolved: too few such units, and those few stay dead because the network has fallen to chance by then \\
\addlinespace[1.5pt]
\addlinespace[4pt]
\multicolumn{2}{@{}l}{\textbf{The smaller step size}}\\*
\addlinespace[1pt]
At step size 0.001 the flat curve of Dohare et al.~is reproduced: 0.74 or more over tasks 1,500--1,999 and no 100-task stretch with a mean below 0.60, in both runs & held \\
\addlinespace[1.5pt]
\addlinespace[4pt]
\multicolumn{2}{@{}l}{\textbf{Inputs in {[}0,~1{]}, to task 6,999}}\\*
\addlinespace[1pt]
The rank of what the head reads tracks the slow decline in accuracy better than the count of working units and the last hidden layer's weight norm do & failed \\
\addlinespace[1.5pt]
The decline reaches a cliff by task 6,999, in 5 or more of 10 runs & held, at the rule's minimum (5 of 10) \\
\addlinespace[1.5pt]
Before the cliff, the rank of the last hidden layer's input falls more than the count of working units does, in 8 of 10 runs & failed \\
\addlinespace[1.5pt]
\addlinespace[4pt]
\multicolumn{2}{@{}l}{\textbf{Changes at the start of each task†}}\\*
\addlinespace[1pt]
A step-size ramp over each task's first 250 updates lowers the burst and the switch-offs (each in 8 of 10 pairs of runs; the switch-offs by a median of 30\% or more) & held \\
\addlinespace[1.5pt]
Training the head alone for a task's first 250 updates lowers the burst and the switch-offs & failed \\
\addlinespace[1.5pt]
\(\star\) The ramp delays the cliff (in 8 of 10 pairs; a median delay of 200 tasks or more, and above twice the spread between runs) & failed \\
\addlinespace[1.5pt]
\(\star\) Training the head alone first delays the cliff, by more than the ramp does & failed: the cliff comes earlier \\
\addlinespace[1.5pt]
\addlinespace[4pt]
\multicolumn{2}{@{}l}{\textbf{The size of the weights}}\\*
\addlinespace[1pt]
With the head zeroed, capping the weights below the head at their starting size delays the fall, or prevents it for 2,000 tasks (the file calls this a test, not a confident prediction) & held; the capped network is a different learner (Appendix F) \\
\addlinespace[1.5pt]
With the head zeroed, weight decay 1e-5 delays the fall, or prevents it for 2,000 tasks & held \\
\addlinespace[1.5pt]
With the head never reset, the cap does not delay the fall & held \\
\addlinespace[1.5pt]
How far each task moves the weights of the two fully connected hidden layers, relative to their size, shrinks before the fall (to below 0.7 of its level over tasks 100--299, in 8 of 10 runs) & held by the rule, at its minimum; the step then rises again, so it is not a stall \\
\addlinespace[1.5pt]
The burst persists under the cap (a burst ratio of 10 or more in 8 or more of the runs measured) & failed (Appendix F) \\
\addlinespace[1.5pt]
The burst persists under weight decay & held \\
\addlinespace[1.5pt]
The burst persists under the cap with the head never reset & unresolved: no run was measured \\
\addlinespace[1.5pt]
The burst persists under weight decay 1e-4 with the head never reset & held \\
\addlinespace[1.5pt]
\addlinespace[4pt]
\multicolumn{2}{@{}l}{\textbf{The residual network}}\\*
\addlinespace[1pt]
The pilot picks step size 0.01 for the ResNet with batch normalization & failed: it picked 0.03 \\
\addlinespace[1.5pt]
The pilot picks step size 0.003 or 0.001 for the ResNet without normalization & failed: it picked 0.01 \\
\addlinespace[1.5pt]
At the unit fixed in advance, switch-offs come in bursts, without normalization & unresolved: too few switch-offs \\
\addlinespace[1.5pt]
The same, with batch normalization & unresolved: too few switch-offs \\
\addlinespace[1.5pt]
At the unit fixed in advance, switch-offs are back within ten tasks, without normalization & unresolved: too few switch-offs \\
\addlinespace[1.5pt]
The same, with batch normalization & unresolved: too few switch-offs \\
\addlinespace[1.5pt]
\addlinespace[4pt]
\multicolumn{2}{@{}l}{\textbf{Other optimizers, to task 1,099}}\\*
\addlinespace[1pt]
The pilot picks step size 0.0003 or 0.001 for Adam & failed: it picked 0.0001 \\
\addlinespace[1.5pt]
The pilot picks step size 0.1 or 0.03 for SGD without momentum & held: it picked 0.03 (the runs stopped by task 658; no conclusion) \\
\addlinespace[1.5pt]
Under Adam the switch-offs come in bursts & held \\
\addlinespace[1.5pt]
Under SGD without momentum the switch-offs come in bursts & unresolved: a value between the rule's bands (runs stopped by task 658; no conclusion) \\
\addlinespace[1.5pt]
Under Adam, switch-offs are back within ten tasks, by the count fixed in advance & held, per switch-off (0.846) \\
\addlinespace[1.5pt]
The same under SGD without momentum & held by the rule, in runs that all stopped by task 658; we draw no conclusion (Appendix I) \\
\addlinespace[1.5pt]
\(\star\) Under Adam no pool of silent units grows in the layer (two thresholds fixed in advance) & failed: a pool of silent units forms and persists (Appendix I) \\
\addlinespace[1.5pt]
The same under SGD without momentum & failed by the rule (runs stopped by task 658; no conclusion) \\
\addlinespace[1.5pt]
\addlinespace[4pt]
\multicolumn{2}{@{}l}{\textbf{Adam, to task 1,999}}\\*
\addlinespace[1pt]
Some runs end at chance, with falls in at least three runs & failed: none ends at chance, and two fall \\
\addlinespace[1.5pt]
\addlinespace[4pt]
\multicolumn{2}{@{}l}{\textbf{The head redrawn at random}}\\*
\addlinespace[1pt]
\(\star\) With the head redrawn at random at every task, the falls come earlier than the zeroed head's range (stated odds, for this row and the next two: about even) & held \\
\addlinespace[1.5pt]
The same against the ten zeroed-head runs of the group on the size of the weights, by that group's timing test & held \\
\addlinespace[1.5pt]
The same against the 40 zeroed-head runs & held \\
\addlinespace[1.5pt]
The burst persists under the redrawn head (a burst ratio of 10 or more in 8 or more of the pairs measured) & held \\
\addlinespace[1.5pt]
The burst is unchanged or larger than under the zeroed head (a ratio of 0.5 or more between the switch-off rates over a task's first 250 updates) & held: unchanged by the band fixed in advance (a ratio of 1.929, inside 0.5 to 2), and higher in 10 of 10 pairs \\
\addlinespace[1.5pt]
More switch-offs at a task's first update than under the zeroed head, in 8 or more of the pairs & held \\
\addlinespace[1.5pt]
Switch-offs are back within ten tasks: a median share of 0.9 or more & held \\
\addlinespace[1.5pt]
More gradient reaches the last hidden layer over a task's first 50 updates, in 8 or more of the pairs & held \\
\addlinespace[1.5pt]
\addlinespace[4pt]
\multicolumn{2}{@{}l}{\textbf{The released data, original protocol}}\\*
\addlinespace[1pt]
The burst is like that of our runs with inputs in {[}0,~1{]} (stated odds: about 80\%) & held \\
\addlinespace[1.5pt]
The coming back is like that of our runs with inputs in {[}0,~1{]} (about 80\%) & held \\
\addlinespace[1.5pt]
Over tasks 1,950--1,999, the runs that have not fallen are nearer the published 0.740 than ours with inputs in {[}0,~1{]} that have not (about 75\%) & held \\
\addlinespace[1.5pt]
There it lies within 0.02 of the published 0.740 (about even) & held \\
\addlinespace[1.5pt]
The first fall, or a divergence before any fall, comes later than in our runs with inputs in {[}0,~1{]}, or not at all (about 70\%, for this row and the next) & held \\
\addlinespace[1.5pt]
Later, with a rank-sum p of at most 0.01 & held \\
\addlinespace[1.5pt]
More than half the runs fall, or diverge before any fall, by task 6,999 (65\%) & held: seven runs fall, and one diverges first \\
\addlinespace[1.5pt]
\addlinespace[4pt]
\multicolumn{2}{@{}l}{\textbf{The released data, head never reset}}\\*
\addlinespace[1pt]
\(\star\) The first fall comes by task 2,999 in more than half the runs, before the zeroed head's (about 85\%) & held \\*
\addlinespace[1.5pt]
Earlier than the zeroed head, with a rank-sum p of at most 0.01 (about 75\%) & held \\
\end{longtable}\addtocounter{table}{-1}}

Some files also state an expectation without a rule to score it. These are outside the table.
In the group on the size of the weights, one account expected the working units of the last
hidden layer to drift toward always off or always on before the fall, and another expected
the spread of their pre-activations to grow with the weights while their shape stayed the same.
With the head zeroed and no weight control, the spread grew 2.1 times before the fall while
the working units' mean over spread fell to 0.92 times: the spread grew with the weights, and
the units did not drift toward the boundaries. The ResNet without normalization was expected to fall before task 2,000 in at least 5 of 10
runs, and fell in 10 of 10 (Appendix D). Under Adam, every first fall in tasks 1,100 to 1,999
was expected to come from a layer that was already silent. Two runs fell there, and both first
falls did; but so did every other task end of those two runs in that stretch (897 of 897 and 898
of 898), so the outcome says little. With the head never reset on the released data, the median first fall was expected
before task 1,000 (stated odds: about 70\%); it was 197.5.

\section{Coming Back, Count by Count}\label{app:B}

Section 3 gives two rules for coming back. This appendix adds a third rule, and gives the same
counts in our other settings and near the fall.

\textbf{Three rules.} A switch-off can be said to have come back by three rules, from the loosest to
the strictest. \emph{One snapshot:} the unit is active at some snapshot within ten tasks; this is the
one-snapshot rule of Section 2, the one fixed in advance on our build. \emph{Working at a snapshot:}
the unit is working, not merely active, at some snapshot within ten tasks. \emph{Task end:} the unit
is working at the end of its own task or of one of the next ten; this is the task-end rule of
Section 2. Over tasks 0 to 999 of
the 40 runs of the original protocol, under SGD with momentum, the three give 98\%, 97\% and 94 to
95\% of switch-offs. Within one task the second rule gives 58\%. In the ten runs on our build in Figure 3 the
task-end rule gives 0.502 within one task and 0.947 within ten, and the one-snapshot rule 0.718
and 0.976.
Switch-offs to near-total silence, on 1 or fewer of the 500 reference images, are back at 6 or
more in 0.83 to 0.87 of cases.

\begin{table}[!ht]
\caption{However coming back is counted, most switch-offs come back, on our build and on the released data. Tasks 0 to 999, under SGD with momentum. In the last column the two shares of strictly dead units are medians over runs; in brackets, our runs with inputs in {[}0,~1{]} counted by the same rule. No test was run between the columns: the groups of runs are not paired, and the released data differ from our build in input scale, centering, pictures and class numbering together.}
\label{tab:4}
\centering\small
\begin{tabular}{@{}>{\raggedright\arraybackslash}p{0.380\textwidth}>{\raggedright\arraybackslash}p{0.230\textwidth}>{\raggedright\arraybackslash}p{0.150\textwidth}>{\raggedright\arraybackslash}p{0.150\textwidth}@{}}
\toprule
 & \textbf{our build, standardized (three groups of ten runs)} & \textbf{our build, inputs in {[}0,~1{]}} & \textbf{the released data (ten runs)} \\
\midrule
switch-offs active at some snapshot within ten tasks (the one-snapshot rule) & 0.974 to 0.978 & 0.974 & 0.973 \\
\addlinespace[2.5pt]
switch-offs working at the end of a task within ten tasks (the task-end rule) & 0.945 to 0.949 & 0.946 & 0.943 \\
\addlinespace[2.5pt]
strictly dead units active again after 10 tasks & 27 to 31\% & 17\% & 0.280 (0.174) \\
\addlinespace[2.5pt]
strictly dead units active again after 100 tasks & 61 to 71\% & 45\% & 0.689 (0.451) \\
\bottomrule
\end{tabular}
\end{table}

\textbf{Other settings (Table 4).} With inputs in {[}0,~1{]} the shares are the same, and on the released
data both rules were fixed in advance. At the smaller step size, in two exploratory runs, the
shares are 0.9572 by the one-snapshot rule and 0.9453 by the task-end rule. Under the redrawn
head 0.960 of switch-offs are back by the one-snapshot rule (Appendix F). In the residual
network with batch normalization, at its secondary units, the share is 0.88 to 0.89 (Appendix
D), and under Adam 0.846 (Appendix I).

\textbf{Strictly dead units.} Of the times a unit is strictly dead at a task end, 27\% find it active
again ten tasks later and 61\% after 100 tasks in the first group of the original protocol (27 to
31\% and 61 to 71\% across the three groups of Table 4). On the released data the two shares are
0.280 and 0.689; no test was fixed in advance for them. These shares look at one later moment,
the end of the tenth or the hundredth task after. Counted that way, at one moment, 0.7708 of
switch-offs are working at the end of the tenth task after (the ten runs of Figure 3; working
is the stricter test), where strictly dead units, counted as active (the looser test), are at
27 to 31\%.

\textbf{Switching off again.} A unit that has come back is off again within one task in 22\% of cases
and within ten in 58\%, against 4.4\% and 27\% for any working unit (the first group of the
original protocol; within ten tasks the share is 0.5951 and 0.5809 in two later groups, and
0.6479 with inputs in {[}0,~1{]}). While the network learns well, each unit of the last hidden layer
switches off about 59 times per 1,000 tasks (77 with inputs in {[}0,~1{]}).

\textbf{Given longer.} Of the 309,400 switch-offs in tasks 0 to 999 of the 40 runs, 4 never come
back before the run's end.

\textbf{Near the fall.} Coming back slips as a run nears its emptying. By the task-end rule, the share
of switch-offs back within ten tasks has a run median of 0.9462 over tasks 0 to 999, 0.9455 over
the tasks 300 to 101 before the emptying, and 0.9246 over the tasks 100 to 11 before it; by the
one-snapshot rule, 0.9756, 0.9761 and 0.9690. Switch-offs also become more frequent, counting
from task 1,000 on: a run median of 8.25 a task over the tasks 500 to 301 before the emptying
(34 runs have enough switch-offs there to count), 13.76 over the tasks 300 to 101 before it, and
22.07 over the tasks 100 to 11 before it. The count stops ten tasks before the emptying. All of this was counted
after the runs.

\section{The Runs and the Data}\label{app:C}

\textbf{The stream.} There are 2,000 tasks, each a two-class problem. The classes of each task come
from a fixed order per run, taken from the authors' class-order file, and every class recurs
every 500 tasks. Each class has 700 images at 32 by 32 pixels, 600 for training and 100 for
testing. A task is 250 passes over its 1,200 training images in minibatches of 100, so 3,000
updates.

\textbf{Our build and the released data.} We built ours in the authors' layout from a public copy of
the downsampled ImageNet: the same 1,000 classes, in other 32 by 32 renderings (center-cropped,
resized and stored as JPEG) and in another numbering. No released image is pixel for pixel one
of ours; about 54\% are the same photographs, framed differently (55.7\% within 20 gray levels
after a center crop, against 1.4\% for a wrong class). The network, the optimizer, the head
reset, the class-order file and the rule that splits training from test images are the
authors'. The input scale, the renderings and the class numbering are not. Because the classes
are numbered differently, the same class-order file gives our runs other pairs of classes.

\textbf{Input scales.} The released files hold pixels in {[}0,~1{]} minus a per-pixel average image, and
the authors' loader applies no scaling, so their network sees centered inputs: a center of 0.0003
to 0.0005 and a spread of 0.25 to 0.27 per color, with a root mean square of 0.26. Our
standardized build standardizes each color channel (center 0, spread 1, root mean square 1).
Our second scale divides pixels by 255 (center 0.41 to 0.48, spread 0.25 to 0.27, root mean
square about 0.52).
Neither of ours is the released data's. With raw inputs, from 0 to 255, the network dies at
task 29.

\begin{table}[!ht]
\caption{The settings run on continual ImageNet. All but the last two use our build, and all but the two ResNets use the original network.}
\label{tab:5}
\centering\small
\begin{tabular}{@{}>{\raggedright\arraybackslash}p{0.240\textwidth}>{\raggedright\arraybackslash}p{0.200\textwidth}>{\raggedright\arraybackslash}p{0.500\textwidth}@{}}
\toprule
\textbf{setting} & \textbf{runs} & \textbf{what differs from the original protocol} \\
\midrule
the original protocol & 40 (ten seeds, each run four times) & nothing \\
\addlinespace[2.5pt]
the smaller step size & 2 & step size 0.001 \\
\addlinespace[2.5pt]
inputs in {[}0,~1{]} & 10 & the input scale; followed to task 6,999 \\
\addlinespace[2.5pt]
step-size ramp & 10 & the step size rises over each task's first 250 updates \\
\addlinespace[2.5pt]
head trained alone first & 10 & only the head is updated in a task's first 250 updates \\
\addlinespace[2.5pt]
head never reset & 15 (ten, and five exploratory) & the head keeps its weights from task to task \\
\addlinespace[2.5pt]
head redrawn at random & 10 & the head is redrawn at each task with PyTorch's default initializer for a linear layer \\
\addlinespace[2.5pt]
weight decay & 10 & weight decay 1e-5 \\
\addlinespace[2.5pt]
weights capped & 10 & after each update, each layer below the head is scaled back to its starting size whenever it has grown past it \\
\addlinespace[2.5pt]
weights capped, head never reset & 10 & both changes \\
\addlinespace[2.5pt]
weight decay, head never reset & 10 & weight decay 1e-4, and the head never reset \\
\addlinespace[2.5pt]
ResNet-20 with batch normalization & 10 & the network; step size 0.03, picked by a pilot rule frozen in advance \\
\addlinespace[2.5pt]
ResNet-20 without normalization & 10 & the network; step size 0.01, picked by the same rule \\
\addlinespace[2.5pt]
Adam & 10 & the optimizer, at step size 0.0001, picked by early accuracy on a four-point pilot \\
\addlinespace[2.5pt]
SGD without momentum & 10 & the optimizer, at step size 0.03 (Appendix I) \\
\addlinespace[2.5pt]
the released data, original protocol & 10 & the data; followed to task 6,999 \\
\addlinespace[2.5pt]
the released data, head never reset & 10 & the data and the head; each run stopped 100 tasks after its first fall \\
\bottomrule
\end{tabular}
\end{table}

\textbf{The 40 runs of the original protocol.} They are ten seeds, each run four times: once in each
of four groups of runs, as that group's comparison. Runs of one seed share their class
order, starting weights and order of minibatches, and part ways within the first task through
the arithmetic of the GPU.

\textbf{The recorder.} The 500 reference images are drawn once, across all 1,000 classes. A unit is
\emph{always on} at a snapshot if it fires on 495 or more of them, and working if it is active and
not always on (Definition 1). Snapshots
come after each of a task's first 250 updates and then every 250, which makes 261 a task. For
every unit of the two fully connected hidden layers the recorder counts the reference images on
which it fires; the strictly dead count also uses the task's 1,200 training images. Unit tests
check the recorder's counts against an explicit count of positive pre-activations, and the
trainer's forward pass against the authors' code with the same seed.

\textbf{Checks before a result counts.} Early accuracy must lie in the range of Dohare et al.,
between 0.81 and 0.92, and at step size 0.001 their flat curve must be reproduced. Ours reads
0.814 and 0.806 over tasks 1,500 to 1,999 in the two runs, with the bursts present (burst
ratios of 98.8 and 100.6).

\textbf{One rerun.} One of the ten redrawn-head runs was run again from scratch, on other hardware,
after it failed a check of its starting state that was fixed in advance, and before any result
of the group was read. The first run is kept and was not scored.

\section{The Residual Network}\label{app:D}

A ResNet-20 (three stages of three basic blocks, widths 16, 32 and 64, global average pooling
and a linear head) runs on the same stream under the same protocol, with batch normalization at
step size 0.03 and without it at step size 0.01. The unit fixed in advance is the ReLU inside
the last residual block. The ReLUs inside the first two blocks of the last stage are secondary
units, also fixed in advance. A channel fires on an image if any of its 64 positions does. With
batch normalization the counts use the reference set's own statistics, so that running
statistics cannot fake a burst or a return.

\begin{figure}[!ht]
\centering
\includegraphics[width=\textwidth]{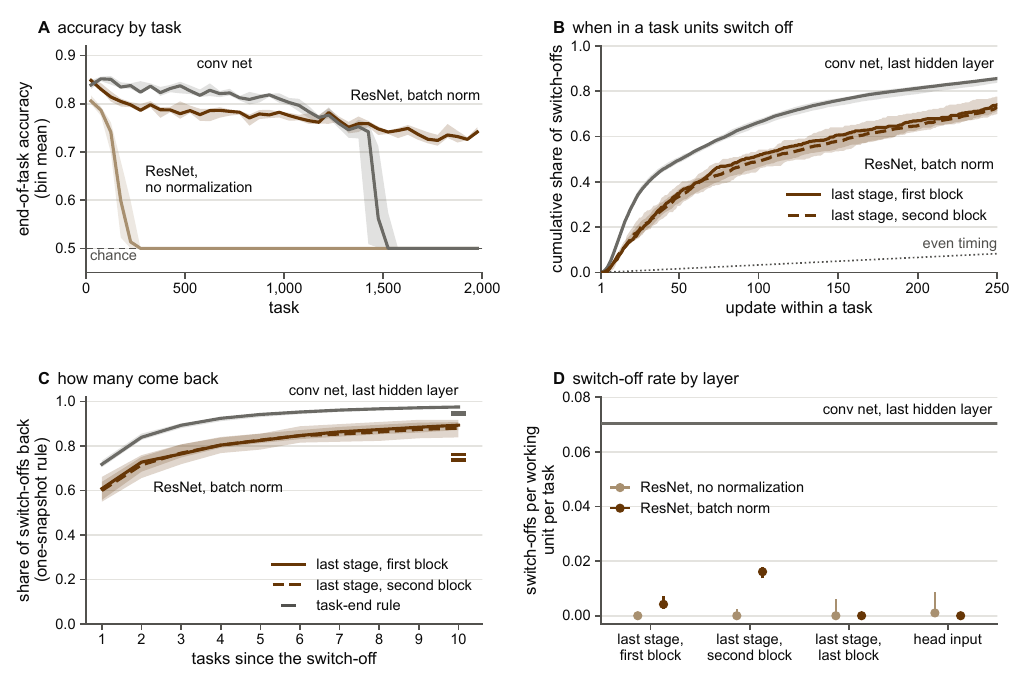}
\caption{\textbf{A residual network shows bursts, and returns per switch-off.} A, accuracy by task for the original network (``conv net'', gray) and the two ResNets. B, when in a task units switch off: the cumulative share of switch-offs by update, with even timing dotted. C, the share of switch-offs back within k tasks; the gray dashes are medians of two earlier groups of runs of the original network. D, the switch-off rate by layer, against the original network's median. The ResNet without normalization is drawn in A and D only.}
\label{fig:8}
\end{figure}

\textbf{Bursts and returns (Figure 8).} At the unit fixed in advance there are too few switch-offs to
test in tasks 0 to 999, in both networks: with batch normalization none in 10 of 10 runs,
because 97\% of its channels fire on 495 or more of the 500 reference images. In the secondary
units of the network with batch normalization, switch-offs come in bursts: 0.73 to 0.74 of a
task's switch-offs fall in its first 250 updates, where even timing would give 0.083, at rates 4
to 17 times lower than in the original network's last hidden layer. They come back per
switch-off: 0.88 to 0.89 within ten tasks by the one-snapshot rule (0.60 to 0.61 within one),
against 0.98 in the original network, and 0.761 and 0.737 by the task-end rule, against 0.945.

\textbf{But not for the layer.} Channels strictly dead at a task end are active again after 10 tasks
in 0 to 1\% of cases and after 100 in 2 to 12\%, against 27\% and 61\% in the original network. Late
in the run, between tasks 1,100 and 1,999, the inner layer of the last block goes silent (50 to
64 of its 64 channels) and the second block's partly, while the channels the head reads stay at
61 to 64 of 64 working through the shortcut. Accuracy erodes from 0.78 to 0.75, with no fall by
task 2,000. Our reading, from this one network, is that a dead hidden layer does not end
plasticity when the head can read around it.

\textbf{Without normalization.} At step size 0.01 this network erodes from task 0 and falls to chance
at tasks 112 to 278 in 10 of 10 runs, with the weight norms of its layers at 1.2 to 4.6 times
their starting values. Its fallen state reverses for a time in 2 of the 10 runs.

\section{Fixed Inputs: The Regression Task}\label{app:E}

The slowly changing regression task of Dohare et al.~has 20 binary input bits: 15 slow ones that
hold for a block of 10,000 examples, one of which flips at each block boundary, and 5 fast ones. The
target is a frozen network of 100 linear-threshold units. We train small ReLU multilayer perceptrons
with plain SGD at step size 0.01 and batch size one, for 300 changes of the task. Within a block a
first-layer unit sees only 32 distinct inputs. A unit that is silent on all of them gets no gradient
until the next flip (Property 1, with a fixed set of inputs), and it cannot return within the block.
The few that wake at a flip mostly switch off again. In the layer next to the output, 94.5\% of
switch-offs are locked to the changes of the task: 81.5\% fall in the re-fitting that follows a
change, and 13\% at the flip itself.

\section{The Head and the Weights}\label{app:F}

This appendix holds the details behind Section 5: the four starts of the head, the step-size
ramp, the two controls on the size of the weights, and the rule that dates a cliff in
accuracy.

\textbf{The four starts of the head.} Table 1 gives the first falls on our build: 1,238 to 1,801 with
the head zeroed, in 38 of 40 runs; 481 to 1,109 with the head redrawn at random (median 791.5),
in all ten runs; 204 to 704 with the head trained alone first (median 590.5), where 8 of the 10
runs fall and 2 diverge first, at tasks 514 and 587; and 48 to 250 with the head never reset, in
all fifteen runs. Under the redrawn head the median first fall is 679 tasks earlier than under
the zeroed head (99\% interval 590 to 912.5).

\textbf{The released data.} There the head never reset brings the first fall to tasks 98 to 454 in 10
of 10 runs (median 197.5), where with the head zeroed no run falls before task 3,972. The
difference of the medians is 5,182.5 tasks (the run that diverged counted with the falls; 99\%
interval from 4,198, with no far bound because two zeroed-head runs had not fallen). The median
first fall with the head never reset comes at 0.037 of the zeroed head's median on the released
data (a run that had neither fallen nor diverged counted at task 7,000) and at 0.074 on our
build, more than ten times sooner on both. The released runs with the head never reset stop 100
tasks after the first fall, when 5 of the 10 are back at or above the 0.52 line, so this is a
result about first falls.

\textbf{Which comparisons were tests.} The random head and the comparison on the released data were
run as tests of the head. Before running the random head we wrote down that it would fall sooner
than a zeroed one, and gave that about even odds; it fell sooner in all ten runs. Before running
the head never reset on the released data we predicted an earlier first fall, at about 85\%. The
head trained alone first was not a test of this kind: it comes from an earlier group of runs, in
which we had predicted that it would delay the fall.

\textbf{Under the redrawn head.} Switch-offs still come in bursts (a burst ratio of 10 or more in 10
of 10 runs), less concentrated than under the zeroed head (74.3\% of a task's switch-offs in its
first 250 updates, against 85.8\%), and there are more of them per task over the same tasks of
the same seed (14.06 against 7.69, medians over runs). At a task's first update the redrawn head
switches a few units off (939 switch-offs, 1.1\% of its 85,976), where the zeroed head switches
none over the same tasks. The gradient into the last hidden layer over a task's first 50 updates
is higher under the redrawn head in all ten pairs of runs (median ratio 1.661), and it is higher
later in the task too. Each pair compares the same tasks at different stages of a run, so these
differences are not the head's direct effect at a given stage. At the task before each fall, 125
to 128 of the 128 units are strictly dead, a count taken at or after the cliff in accuracy, which
says nothing about order.

\textbf{Strictly dead units under two other starts.} With the head trained alone first, 6 to 26 units
are strictly dead at task 400, against 1 to 5 under the zeroed head. With the head never reset,
17 to 115 are at the task before the fall. Which comes first, the pile-up or the early fall, is
not established.

\textbf{The step-size ramp.} The ramp raises the step size over each task's first 250 updates. It defers
the burst: switch-offs in a task's first 50 updates fall by 96\%. It halves the switch-offs (3.28 a
task, against 7.50) and those not back within ten tasks (0.083 a task, against 0.164, in 10 of 10
pairs), without delaying the fall (median 1,441, against 1,515.5). The test fixed in advance used
the \emph{cliff rule}, which dates a sudden drop in accuracy: the first task whose 20-task mean accuracy
is below 0.55 and at least 0.15 below the mean over the 200 tasks ending 100 tasks earlier. It is a
second rule on accuracy, beside the fall rule of Definition 4, and it says nothing about the layer.
By it the drop comes later under the ramp in 4 of the 10 pairs of runs of the same seed, and the
median paired difference is \(-126\) tasks (negative means earlier under the ramp), with a 99\%
interval from \(-225\) to \(+163\), against a spread between runs of 160 tasks. We had predicted that
the ramp would delay the fall (Table 3). The comparison is not pure: under the ramp the last hidden
layer's weights also grow 14\% faster, which could bring the fall forward. To hide a delay, that
change would have to cancel the effect of removing half the switch-offs.

\begin{figure}[!ht]
\centering
\includegraphics[width=\textwidth]{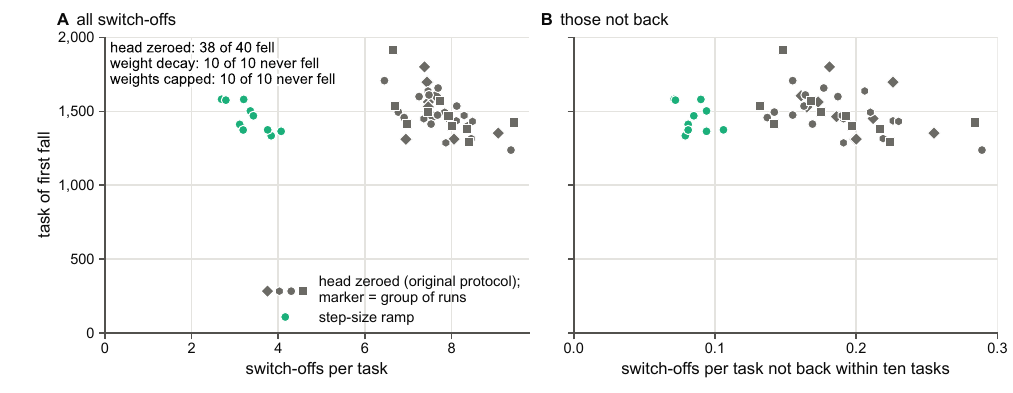}
\caption{\textbf{Switch-offs per task against the first fall, run by run.} Each run's first fall against its switch-offs per task while the network learns well, for the four groups of runs of the original protocol (one marker per group) and for the step-size ramp. A, all switch-offs. B, switch-offs not back within ten tasks. One run does not fall and is drawn at task 1,913, where its accuracy drops suddenly (Appendix G). Under weight decay and with the weights capped no run fell, and the counts are written in the panel.}
\label{fig:9}
\end{figure}

\textbf{Within a group of runs (Figure 9).} Within a group of ten runs, those with more switch-offs
not back within ten tasks tend to fall sooner: the rank correlation is between \(-0.27\) and
\(-0.65\) in four of the five groups, and \(-0.04\) in the fifth. We observed this after the runs
and did not test it. The size of the last hidden layer's weights is a confound that we did not
test.

\begin{figure}[!ht]
\centering
\includegraphics[width=\textwidth]{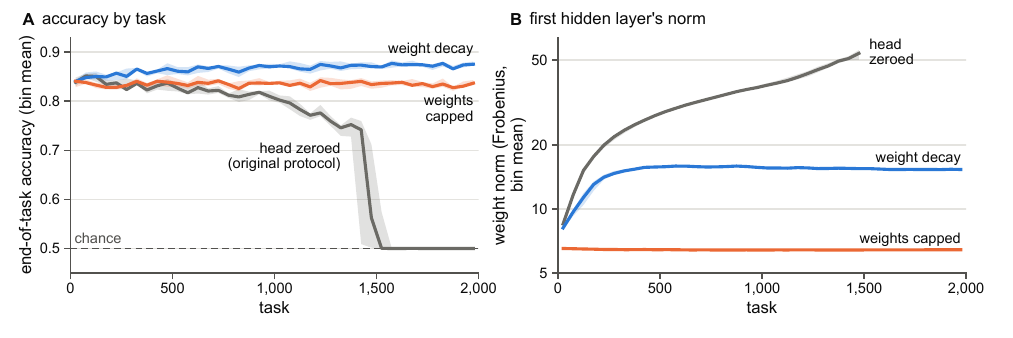}
\caption{\textbf{With the weights kept from growing, no run falls in 2,000 tasks.} A, accuracy by task: the median and the interquartile band for weight decay, the capped weights and the original protocol. B, the norm of the first hidden layer's weights, on a log axis; each run is cut at its first fall.}
\label{fig:10}
\end{figure}

\textbf{Weight decay (Figure 10).} With weight decay 1e-5, within 10\% of the per-update decay of the
L2 setting of Dohare et al., no run falls by task 1,999, in 10 of 10. Accuracy is 0.873 over
tasks 1,500 to 1,999, there is no early cost, and the burst persists (a burst ratio of 40.7,
against 56.9). The norm of the first hidden layer's weights settles at 15.3 to 15.9 from task 500,
where without weight decay it reaches 51.

\textbf{The cap (Figure 10).} After each update we scale every layer below the head back to its
starting size whenever it has grown past it. This also prevents the fall for 2,000 tasks, in
10 of 10 runs. But the capped network is a different learner: the rank of what the head reads is
2.5, against 34 to 47, and heads saved ten tasks earlier read 0.529 on the current network,
against 0.655. Under the cap the burst comes later (the switch-off rate peaks near update 76)
and is smaller (2.1 switch-offs a task, against 7.8), but it is as concentrated in a task's
first 250 updates (83\%, against 86\% without the cap). Its burst ratio, which reads only a task's
first 50 updates, is 8.6, below the bar of 10 fixed in advance, so by the frozen rule the
prediction that the burst persists failed (Table 3). That rule took a low ratio to mean
switch-offs spread evenly over the task, which is not the case here; we record this as a
deviation. With the head never reset the cap does not help: all ten runs fall, at tasks 46 to
105 (median 62, against 107 without the cap).

\textbf{Weight decay with the head never reset.} With weight decay 1e-4, ten times the strength
above, and the head never reset, all ten runs fall by task 1,999, at tasks 30 to 1,980, and 8 of
10 outlast the median of the runs without it (528, against 107). By its own test this comparison
is unresolved, and it is not a test of the weights' size: 3 of 10 runs fail a check fixed in
advance, and the decay also shrinks the head.

\textbf{Working units (Figure 11).} Figure 11 draws the working units of the last hidden layer under
four of the settings on our build.

\begin{figure}[!ht]
\centering
\includegraphics[width=3.25in]{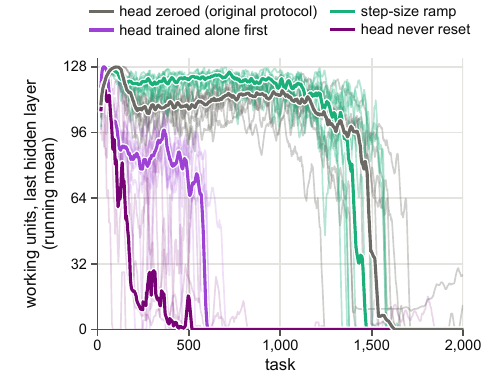}
\caption{\textbf{Working units by head setting.} The working units of the last hidden layer by task (a running mean) under four settings: the head zeroed, the step-size ramp, the head trained alone first and the head never reset. Faint lines are runs, and bold lines are medians. Working units leave out always-on units, so these counts sit below the active units of Figure 4.}
\label{fig:11}
\end{figure}

\section{The Falls, Run by Run}\label{app:G}

Section 4 follows the median run to its fall. This appendix gives the counts run by run, on our
standardized build and then on the released data.

\textbf{Our build.} Of the 40 runs of the original protocol, 38 fall to chance. Of the other two, one
drops suddenly at task 1,913 to a level just above chance (a mean accuracy of 0.559 over its last
100 tasks), and one slides to between 0.56 and 0.60. The last hidden layer drops to 8 or fewer
active units in 40 of 40 runs, to none in 19, and before the fall to chance in 37 of the 38 runs
that fall. The first task end at exactly chance comes a median of 0.5 task from the emptying (Figure
12A). From half its level to 8 or fewer takes at most 2 task ends in 29 of the 40. In 7 of the 38
falling runs, task ends inside the fall hold more than 8 working units, at most 21. Strictly dead
units rise before the emptying (run medians of 2.5, 5.4 and 10.3 of 128 over the three windows of
Figure 12B) but stay a small part of the layer until it. Over the 200 tasks before the emptying,
most of the units that leave the active count are silent without being strictly dead: the count of
silent units goes from 33.7 to 68.1, and that of strictly dead units from 7.1 to 20.9. With inputs
in {[}0,~1{]}, 9 of the 10 runs fall to chance, at tasks 1,956 to 2,404, and one diverges at task 2,077,
before any fall.

\textbf{After the emptying (Figure 12C).} The emptied state is where most runs finish, but a layer can
leave it. After the emptying, 20 of the 40 runs rise above 8 active units at least once, 10 of
them for 20 or more task ends, and 5 return to half the level before the emptying; the longest
return lasts 303 tasks. In the end 34 of the 40 finish the stream at 8 or fewer.

\begin{figure}[!ht]
\centering
\includegraphics[width=\textwidth]{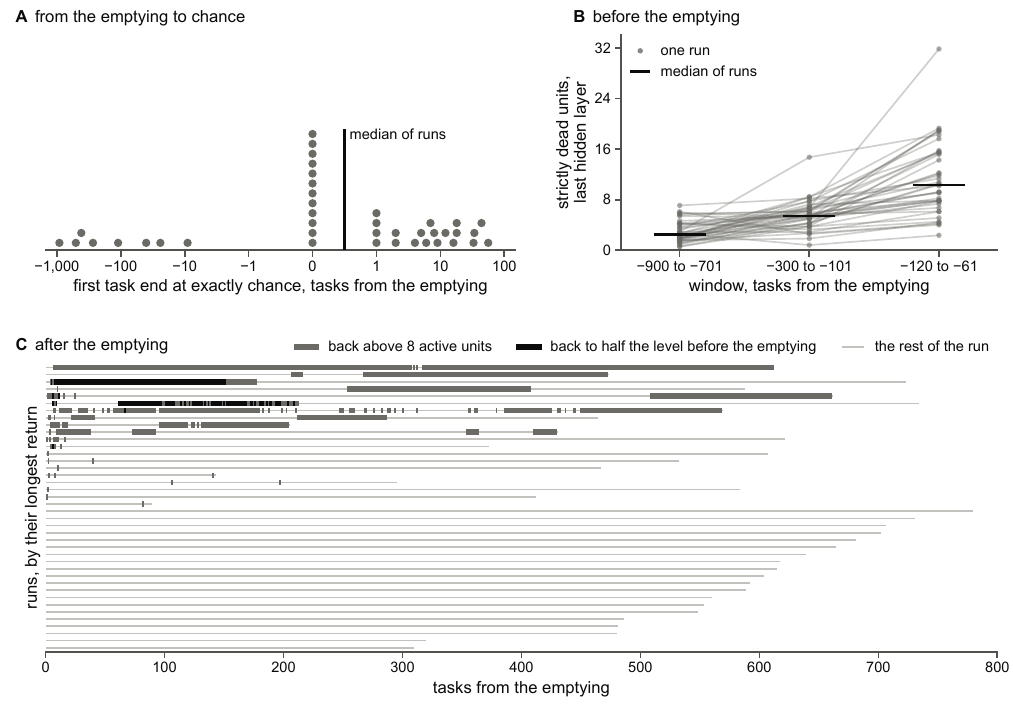}
\caption{\textbf{The 40 runs of the original protocol around the emptying.} A, from the emptying to chance: each run's first task end at exactly chance, in tasks from the emptying; apart from two runs, the points far to the left are single task ends at exactly chance while the run was still learning. B, strictly dead units of the last hidden layer over three windows before the emptying; the bars are medians of runs. C, after the emptying: one row per run, marked gray where the layer is back above 8 active units and black where it is back to half its level before the emptying.}
\label{fig:12}
\end{figure}

\textbf{The released data (Figure 13).} At each of the seven falls 0 to 2 units are active when the
fall rule fires, and a median of 110 of the 128 are strictly dead. The layer first reaches 8 or
fewer active units a median of 18 tasks before the fall rule fires (15 to 106 in six runs; in
the seventh, 2,344 tasks before, with learning going on in between). In five of the seven it
goes from 75--108 active units to 0--6 within one task. Before the emptying it thins little: 99.6,
97.0, 102.1 and 91.7 active units over the four windows of the 200 tasks before it (200 to 101,
100 to 61, 60 to 21 and 20 to 1 tasks before), where our build reads 94, 80, 71 and 60, with the
last window below the first in six of the seven runs, by 5.5 to 15.4 units. One task before the
emptying a median of 78 units are active (12 to 108; on our build 39.5), and at the emptying a
median of 82 of the 128 are strictly dead (20 to 128; on our build 116.5). Accuracy over the
four windows is 0.629, 0.635, 0.610 and 0.645, one task before the emptying 0.750, and at it
0.525 (on our build: 0.757, 0.756, 0.755 and 0.761; 0.835; 0.505). The layer also reaches 8 or
fewer active units in two runs that had not fallen. All of this was read after the runs, on
seven falls, with our implementation, and the two datasets differ in input scale, centering,
pictures, class numbering and accuracy level.

\begin{figure}[!ht]
\centering
\includegraphics[width=3.25in]{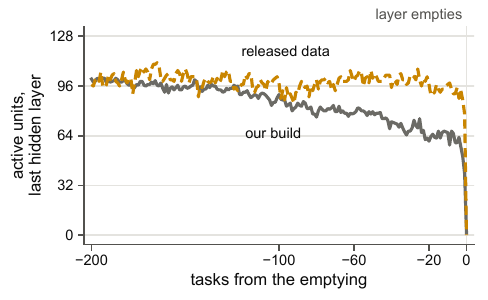}
\caption{\textbf{Before it empties, the layer thins on our build and thins little on the released data.} The median count of active units over the 200 tasks before the emptying: the 40 runs on our standardized build, and the seven runs that fall on the released data (a median of seven, so it jumps from task to task). A comparison made after the runs.}
\label{fig:13}
\end{figure}

\textbf{When runs fall on the released data.} Past task 2,000 the runs keep declining: their accuracy
averages 0.734 over tasks 2,000 to 2,499, 0.705 over tasks 2,500 to 2,999 and 0.686 over tasks
3,000 to 3,499, all before any run has fallen, where over tasks 0 to 49 it read 0.844. Seven
runs fall to chance, at tasks 3,972 to 6,177. One diverges at task 5,218, before any fall. Two had done neither by task 6,999. A run had fallen or
diverged in 0 of 10 cases by task 2,999, in 3 of 10 by task 5,000, and in 8 of 10 by task 6,999.
The test fixed in advance dated each run by its first fall, or by its divergence if that came
first, and counted a run with neither at task 7,000. So dated, the median run on the released
data reaches task 5,380, and the median of our runs with inputs in {[}0,~1{]} reaches task 2,187.5:
later by 3,192.5 tasks (99\% interval from 2,251.9, with no upper bound because two runs had
neither fallen nor diverged).

\textbf{How sudden.} With the head zeroed, the fall is abrupt at the resolution of the 20-task mean,
on the released data and on our build with inputs in {[}0,~1{]}. From its last value of 0.60 or more to below 0.52, the mean takes
7 to 14 tasks in six of the seven falls on the released data (98 in the seventh), and 8 to 24 in
the nine falls read in our runs with inputs in {[}0,~1{]}. A fall inside one task would read about
the same: a one-task step from 0.63 to 0.50 reads 13.

\textbf{After the first fall.} On the released data 4 of the 7 falls came back above the 0.52 line
for a time, two of them still above it at task 6,999. In our runs with inputs in {[}0,~1{]}, 5 of
the 9 did, none of them above the line after task 2,967. The spans that follow the falls differ
(822 to 3,027 tasks on the released data, 4,595 to 5,043 in ours), so the two counts are not
over equal spans.

\section{Two Comparisons with Other Work}\label{app:H}

\textbf{Mavros and Kolomvatsos.} In a public code repository, Mavros and Kolomvatsos (2026) follow
units across the tasks of permuted MNIST under SGD with momentum, and report that dead units
come back on their own. Their counts and ours can be set side by side only when computed by the
same rule. A figure in the repository gives the share of the last hidden layer's dead spells
that end within one task, and within ten: about 46\% and about 95\%, as we read them off the
figure. The matching count of ours is the share of switch-offs working again at some snapshot
within one task and within ten, 58\% and 97\% (the second rule of Appendix B). The two are close
within ten tasks, and further apart within one. Their benchmark and their network differ from
ours.

\textbf{One run of Wang et al.} Wang et al.~(2025) show one run of this network with ReLU units and
cross-entropy (their Fig. 4d, read off the figure) that declines without reaching chance. Their text describes the head both ways, zeroed and redrawn at random. Under
our protocol runs fall to chance within 2,000 tasks both ways: 38 of 40 with the head zeroed,
and all ten, earlier, with the random head. That run's inputs and initialization are not stated,
and on the released data only 3 of our 10 runs had fallen by task 5,000. We neither reproduce
nor refute it.

\section{Adam, Block by Block}\label{app:I}

We ran Adam at step size 0.0001, picked by early accuracy on a four-point pilot (the smallest of
four tried), with the head zeroed at every task and Adam's state kept across tasks: ten runs,
read to task 1,099 and then continued to task 1,999. Two of the ten meet a stopping rule by task
1,099, one by the fall rule at task 642 and one by the cliff rule of Appendix F at task 469. Both
recover: over tasks 950 to 999 they read 0.602 and 0.754. We call the other eight the runs with
no stop.

\textbf{Bursts and returns.} The switch-offs come in bursts: a median burst ratio of 96.1, and a
median of 0.811 of a task's switch-offs in its first 250 updates, where even timing would give
0.0854. The switch-off rate peaks at update 7. Of the switch-offs, 0.846 are back within ten
tasks by the one-snapshot rule and 0.772 by the task-end rule. These are shares of switch-offs,
not of units.

\begin{table}[!ht]
\caption{Under Adam the layer goes silent after the first 250 tasks, and accuracy erodes. Tasks 0 to 999; medians over the runs read in each block. The strictly dead column is for the eight runs with no stop, and was counted after the runs.}
\label{tab:6}
\centering\small
\begin{tabular}{@{}>{\raggedright\arraybackslash}p{0.100\textwidth}>{\raggedright\arraybackslash}p{0.080\textwidth}>{\raggedright\arraybackslash}p{0.240\textwidth}>{\raggedright\arraybackslash}p{0.170\textwidth}>{\raggedright\arraybackslash}p{0.170\textwidth}>{\raggedright\arraybackslash}p{0.090\textwidth}@{}}
\toprule
\textbf{tasks} & \textbf{runs read} & \textbf{switch-offs back within ten tasks (the task-end rule)} & \textbf{units silent at a task's end, of 128} & \textbf{strictly dead at a task's end, of 128} & \textbf{accuracy} \\
\midrule
0 to 249 & 10 & 0.911 & 8.59 & 6.52 & 0.820 \\
\addlinespace[1pt]
250 to 499 & 9 & 0.746 & 105.24 & 80.51 & 0.765 \\
\addlinespace[1pt]
500 to 749 & 8 & 0.732 & 113.18 & 89.96 & 0.748 \\
\addlinespace[1pt]
750 to 999 & 8 & 0.742 & 114.70 & 89.19 & 0.702 \\
\bottomrule
\end{tabular}
\end{table}

\begin{table}[!ht]
\caption{The same ten Adam runs continued to task 1,999; medians over the ten runs. The two tables are read on different sets of runs, and no trend is read from one into the other.}
\label{tab:7}
\centering\small
\begin{tabular}{@{}>{\raggedright\arraybackslash}p{0.160\textwidth}>{\raggedright\arraybackslash}p{0.300\textwidth}>{\raggedright\arraybackslash}p{0.100\textwidth}@{}}
\toprule
\textbf{tasks} & \textbf{strictly dead at a task's end, of 128} & \textbf{accuracy} \\
\midrule
1,000 to 1,249 & 74.58 & 0.715 \\
\addlinespace[1pt]
1,250 to 1,499 & 66.99 & 0.703 \\
\addlinespace[1pt]
1,500 to 1,749 & 55.27 & 0.669 \\
\addlinespace[1pt]
1,750 to 1,999 & 59.50 & 0.687 \\
\bottomrule
\end{tabular}
\end{table}

\textbf{The layer (Table 6).} From tasks 250 to 499 on, most of the layer is silent at a task end. In
each of the eight runs with no stop there is a first task end, at tasks 197 to 472 (median
227.5), with 65 or more of the 128 units silent and a median of 65 or more silent over the next
50 task ends. The majority is not permanent: in two of the eight, the mean count of active units
at task ends is back at 74.30 to 95.16 of 128 in a later block. Of the times a unit is strictly
dead at a task end, 0.025 find it active ten tasks later and 0.059 after 100 (pooled over the
runs' pairs; the medians of runs are 0.029 and 0.058). Under SGD with momentum the pooled share
after 100 tasks is 0.667, and the medians of runs are 27\% and 61\% (Section 3). Of the 709 units
strictly dead at task 500
in the eight runs, 499 are active at one or more of the 499 later task ends before task 1,000,
but only 8 at task 510 and 30 at task 600, and 187 stay silent on the reference images at every
recorded moment to task 999. These last counts were made after the runs.

\textbf{Accuracy (Tables 6 and 7).} Accuracy declines over the stream: 0.837 over tasks 0 to 49,
0.749 over tasks 450 to 499 and 0.720 over tasks 950 to 999 (means over the ten runs). By
250-task block from task 1,000 it is 0.715, 0.703, 0.669 and 0.687 (medians over runs), lower in
the last block than the first in 8 of 10 runs. Over tasks 1,750 to 1,999, between 0.084 and 0.672 of a run's
task ends are below 0.6 test accuracy (median 0.28).

\textbf{No run ends at chance by task 1,999.} There the 20-task mean is 0.597 to 0.790. In two runs
it falls below 0.52 six times in tasks 0 to 1,999, once at task 642 and five times after task
1,100, for 4 to 109 tasks, and recovers each time. At each of the six falls the layer reads 0
active units at the onset, with 97 to 128 of its 128 units strictly dead. A fall is dated by a
20-task mean, which lags the emptying, so 0 active units at the onset is close to forced and is
not a claim about mechanism. We had predicted that some runs would end at chance, with falls in
at least three; none ends at chance, and two fall. By the same rule, 33 of the 39 runs under
SGD with momentum that stay finite to task 1,999 end at chance.

\textbf{Under Adam at this step size, 8 or fewer active units does not mark a fall.} In the eight
runs with no stop, the last hidden layer has 8 or fewer active units at 84 to 203 of 1,100 task
ends per run (median 155); in the other two, a stop comes 16 and 11 tasks after the first such
task end. In ten runs under SGD with momentum, no task end in tasks 0 to 999 has 8 or fewer
active units. So the order ``the layer empties, then the network falls'' is one we state for SGD
with momentum only. Across the eight runs, accuracy over tasks 250 to 999 ranks with the count of
active channels in the third convolutional layer and not with the count of active units in the
last hidden layer. This is a description across runs, made after them, and it supports no
causal statement; both counts fall with time in every run.

\textbf{SGD without momentum.} SGD without momentum, at step size 0.03 picked by early accuracy on a
four-point pilot, did not last the stream (all ten runs stopped by task 658, seven with
non-finite weights), and we draw no conclusion about momentum from it.

\section{How Deep Strictly Dead Units Sit}\label{app:J}

This appendix is a description made after the runs, on ten runs under SGD with momentum and the
ten under Adam (at step size 0.0001, picked by early accuracy on a four-point pilot), at task
ends 10 to 999. The optimizer, the step size and the size of the head differ between the two
groups of runs, so it is a description, and it says nothing about why.

Take the strictly dead units of the last hidden layer with no reference image above zero: 73\% of
the strictly dead (unit, task end) pairs under SGD with momentum, and 92\% under Adam. Among
them, Adam's sit deeper relative to their movement. \emph{Depth} is how far below zero a unit's
largest pre-activation over the reference images sits, \emph{movement} is the median task-to-task
change of that maximum over the ten preceding tasks, and \(z\) is their ratio. The median \(z\) is
3.62 under Adam, against 1.30 under SGD with momentum (median depth 2,867 against 6.36, and
median movement 783 against 4.77, each in its own optimizer's pre-activation scale).

We then compare the two optimizers in the same \(z\) bin, for the nine lower deciles of the \(z\)
values under SGD with momentum, which hold 90\% of its pairs and 56\% of Adam's. The share of
these units active at one or more of the next 1, 10 and 100 task ends differs by at most 0.012
at one task (every share below 0.06), by up to 0.25 at ten (lowest decile: 0.57 under SGD with
momentum, 0.32 under Adam) and by up to 0.40 at 100 (ninth decile: 0.83 and 0.43), with Adam's
the lower in all nine bins at ten and 100 tasks. Counted at the end of task \(k + 100\) exactly, \(z\) ranks the return under
neither optimizer. The strictly dead units with one to five reference images above zero (27\% and
8\% of the pairs) were read apart: their share active again is the higher at every lag (run
medians of 0.147, 0.65 and 0.98 under SGD with momentum, and 0.063, 0.34 and 0.74 under Adam).

\end{document}